\pdfoutput=1
\documentclass[11pt]{article}

\usepackage[preprint]{acl}
\usepackage{tcolorbox}
\tcbuselibrary{skins, breakable}

\usepackage{enumitem}

\usepackage{xcolor}
\usepackage{times}
\usepackage{latexsym}
\usepackage{booktabs}
\usepackage{amsmath}
\usepackage{amssymb}

\usepackage{multirow}

\usepackage[T1]{fontenc}

\usepackage[utf8]{inputenc}
\usepackage{microtype}

\usepackage{inconsolata}

\usepackage{graphicx}
\usepackage{colortbl}

\title{Beyond Task Completion: Measuring AI's Ability to
Anticipate\\ Human Work}

\author{Yanguang Liu\textsuperscript{1}, Hekun Huang\textsuperscript{1}, \textbf{Mengnan Du\textsuperscript{2*}}\\
\textsuperscript{1}New Jersey Institute of Technology \, \\
\textsuperscript{2}The Chinese University of Hong Kong, Shenzhen\\
\small\texttt{yanguang.liu@njit.edu}, \small\texttt{liuy46@engineering.upenn.edu}, 
\small\texttt{mengnandu@cuhk.edu.cn}\\[2pt]
\small\textsuperscript{*}Corresponding author
}

\usepackage{placeins}

\usepackage[normalem]{ulem}
\begin{document}
\maketitle
\begin{abstract}

Predicting remaining human work is essential
for planning and resource allocation, yet
remains underexplored in AI evaluation.
Existing benchmarks primarily assess task
execution or prediction accuracy, without
distinguishing numerical estimates from
task-specific forecasting skill and evidence use.
We introduce EFFORT-Bench, a benchmark for
information-conditional human-effort forecasting,
built from 39,522 legal matters, 2.58 million
timecard entries, and 3.11 million recorded
team person-hours.
Combining longitudinal records and narratives
with six information states and controlled
evidence perturbations, EFFORT-Bench evaluates
forecasting accuracy, instance-specific
discrimination, evidence grounding, and
uncertainty reliability.
Evaluating 12 LLMs and 10 non-LLM baselines,
we find that (1) conventional supervised
methods remain competitive with frontier
LLMs, while 19 of 20 eligible baselines
demonstrate significant instance-specific
ranking skill beyond task-category priors;
(2) additional information does not
consistently improve predictions, and
similarly accurate models exhibit different
evidence-grounding patterns; and
(3) strong forecasting performance does not
guarantee calibrated uncertainty or effective
uncertainty-based selective prediction.
These findings reveal distinct forecasting capabilities beyond aggregate prediction accuracy.
EFFORT-Bench provides a multidimensional
framework for evaluating AI's ability to
anticipate human work, use task-specific
evidence, and quantify uncertainty reliably.
Code and data are available at \url{https://github.com/pandanova-lab/EFFORT-Bench}.

\end{abstract}

\begin{figure*}[t]
  \centering
  \includegraphics[width=0.93\textwidth,height=8.8cm]
  {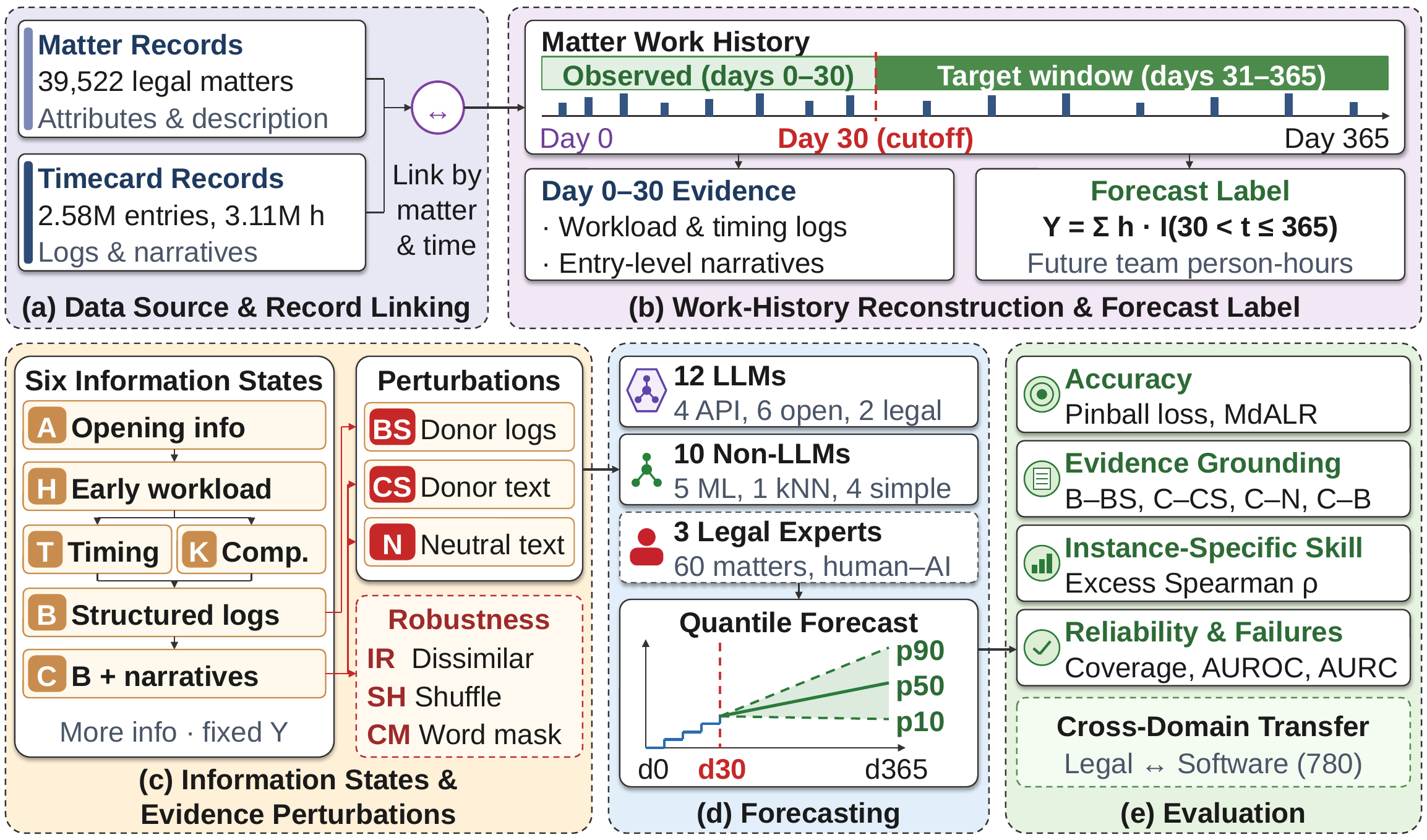}
  \caption{Overview of the \textsc{Effort-Bench} construction and evaluation pipeline. The process consists of five stages: (a) Data Source \& Record Linking, (b) Work-History Reconstruction \& Forecast Label, (c) Information States \& Evidence Perturbations, (d) Forecasting, and (e) Evaluation.}
  \label{fig:overview}
\end{figure*}

\section{Introduction}
\label{sec:introduction}

How much human work remains to complete a task?
As AI systems increasingly support agent planning,
progress monitoring, and human--AI collaboration,
anticipating future human effort becomes an important
capability. Yet such forecasting is challenging:
professional tasks evolve, information is incomplete,
and similar tasks may require substantially different
amounts of work. Despite its practical importance,
the ability of AI systems to anticipate human work
remains largely unexplored.

Recent research has connected AI capabilities to
human task completion time.
Kwa et al.~\citep{kwa2025measuring} measure the
duration of tasks AI agents can successfully complete,
while Liu et al.~\citep{liu2026bridge} infer human
completion time from model performance.
However, \emph{executing a task} and
\emph{anticipating the human effort it requires}
are distinct capabilities.
A model may generate plausible estimates from
historical averages without distinguishing individual
tasks or meaningfully using task-specific evidence.
Thus, aggregate prediction accuracy alone cannot
establish whether AI systems can reliably anticipate
future human work.

We introduce \textbf{EFFORT-Bench}, a benchmark for
\emph{information-conditional human-effort forecasting}:
predicting the distribution of future human work from
incomplete and evolving task information.
Constructed from longitudinal records of an
international law firm, the dataset comprises
39,522 legal matters, 2.58 million timecard entries,
and 3.11 million recorded team person-hours.
These records link task characteristics with
timestamped activities, structured work histories,
and natural-language narratives.
Our primary evaluation includes 1,000 held-out matters
from 681 clients, where models observe information
available through day 30 and predict team person-hours
recorded during days 31--365.

EFFORT-Bench evaluates four complementary dimensions:
\emph{prospective forecasting},
\emph{instance-specific discrimination},
\emph{evidence grounding}, and
\emph{uncertainty reliability}.
Six controlled information states assess how models
use combinations of task information,
while matched perturbations replace, neutralize,
or remove task-specific evidence without changing
the future outcome.
Task-ranking and stratified permutation diagnostics
distinguish individual-task discrimination from
broad category priors.
Probabilistic scoring, calibration, and selective
prediction assess forecasting reliability.

Through evaluating 12 LLMs and 10 non-LLM baselines,
we find that conventional supervised methods
remain competitive with frontier LLMs.
Additional information does not consistently
improve forecasts, and similarly accurate models
differ substantially in their dependence on
task-specific evidence.
Although 19 of 20 eligible baselines exhibit
significant instance-specific ranking gains,
strong forecasting performance does not guarantee
calibrated uncertainty or reliable failure detection.
These findings characterize complementary dimensions of AI's ability to anticipate human work.
An exploratory evaluation with three
legal experts further suggests that
professional judgment benefit more
from newly observed work records than
current LLM forecasts.
Human--AI forecast combinations also
illustrate the benchmark's potential
for studying collaborative prediction.
Our contributions are threefold:

\begin{itemize}
\setlength{\itemsep}{0pt}
\setlength{\parsep}{0pt}
\setlength{\topsep}{2pt}
\setlength{\partopsep}{0pt}

    \item We introduce EFFORT-Bench, a longitudinal benchmark for forecasting future human effort, evaluating a capability distinct from AI task execution and task difficulty estimation.

    \item We develop six information states and matched
    evidence perturbations to assess whether models
    benefit from correct task-specific information
    rather than relying solely on numerical priors.

 \item We combine instance-specific ranking and stratified permutation controls with uncertainty calibration and selective prediction to evaluate forecasting beyond aggregate accuracy. Benchmarking 22 methods reveals substantial differences in task-specific discrimination, evidence use, and reliability.

\end{itemize}

\section{Related Work}
\label{sec:related_work}

\subsection{Evaluating AI on Human Tasks}

Recent benchmarks evaluate AI systems on realistic,
multi-step tasks, including
AgentBench~\citep{liu2024agentbench} for interactive
environments, WebArena~\citep{zhou2024webarena} and
OSWorld~\citep{xie2024osworld} for web and
computer-based tasks, and
SWE-bench~\citep{jimenez2024swebench} for real-world
software engineering issues. More closely related to human work,
\citet{kwa2025measuring} introduce the
task-completion time horizon, measuring
the duration of tasks AI agents can
successfully complete.
\citet{liu2026bridge} propose BRIDGE,
which infers human task completion time
from model performance.
Unlike these approaches to AI execution
and task difficulty, EFFORT-Bench examines
a complementary capability: \emph{anticipating future
human effort} from incomplete and evolving
task information, even when the task
remains human-executed.

\subsection{Forecasting from Evolving Information}

Recent advances explore foundation models for
forecasting.
Time-LLM~\citep{jin2024timellm}
adapts pretrained language models for
time-series forecasting, while
Chronos~\citep{ansari2024chronos}
develops pretrained probabilistic forecasting models.
In professional domains,
FinCall-Surprise~\citep{shu2026fincall}
introduces a multimodal benchmark
for earnings surprise prediction, while
MM-FinEval~\citep{shu2026mmfineval}
evaluates multimodal models on
real-world financial forecasting.

Human-effort forecasting introduces additional
challenges as professional tasks evolve and their
progress is documented through structured records
and natural-language narratives. EFFORT-Bench
evaluates forecasting under multiple information
states to examine whether models benefit from
newly available evidence and distinguish individual
tasks beyond historical reference-class predictions.

\subsection{Evidence Grounding and Context Use}

NLP research reveals limits in LLMs'
context use.
LongBench~\citep{bai2024longbench} and
LongBench v2~\citep{bai2025longbenchv2}
evaluate long-context understanding and reasoning.
RULER~\citep{hsieh2024ruler} distinguishes
retrieval from reliable understanding.
\citet{liu2024lost} show inconsistent use of
relevant information in long contexts.

In domain-specific evaluation,
FinChart-Bench~\citep{shu2026finchart}
evaluates financial chart comprehension,
while Recognition Is Not
Grounding~\citep{qian2026recognition}
examines multilingual financial evidence extraction.
FActScore~\citep{min2023factscore}
evaluates factual support, while retrieval-augmented
generation~\citep{lewis2020retrieval}
demonstrates the value of external evidence.

EFFORT-Bench extends this perspective
to prospective quantitative forecasting.
By comparing
correct, swapped, neutral, shuffled, and masked
narratives while preserving future outcomes, we
assess whether models benefit from task-specific
linguistic evidence rather than merely responding
to additional context.

\subsection{Uncertainty and Human--AI Forecasting}

Reliable forecasting requires accuracy
and meaningful uncertainty estimates.
\citet{gneiting2007strictly} formalize proper
scoring rules for probabilistic prediction,
while \citet{kapoor2024know} highlight LLM
uncertainty and calibration challenges.
Selective prediction withholds
unreliable predictions
\citep{geifman2017selective}.
\citet{bondi2022role} study human--AI interaction
in selective prediction, while
\citet{hemmer2023learning} examine learning
to defer with limited expert predictions.
These studies have motivated the joint evaluation of
human and AI forecasts.

EFFORT-Bench combines probabilistic
scoring, calibration, and selective
prediction with an exploratory
human-expert baseline and fixed
human--AI combinations.
These evaluations distinguish
accuracy, evidence grounding,
instance-specific discrimination,
and uncertainty reliability.

\section{EFFORT-Bench Dataset}
\label{sec:data}

We introduce EFFORT-Bench, a longitudinal benchmark
for \emph{information-conditional human-effort
forecasting}. By linking observed professional
workloads with structured records and natural-language
narratives, EFFORT-Bench evaluates
prospective forecasting, task-specific evidence
use, and uncertainty reliability.

\subsection{Data Source and Construction}
\label{sec:data_source}

EFFORT-Bench is constructed from de-identified
administrative records of a large international
law firm (Firm A). The records span 2015--2018
and cover thousands of clients across diverse
legal practices.
As illustrated in Figure \ref{fig:overview}, the dataset integrates two sources:
\emph{matter-level records}, containing practice
classifications, client industry, geography, and
administrative attributes; and
\emph{timecard-level records}, containing timestamped
activities, natural-language narratives, task codes,
recorded hours, billed amounts, and attorney information.
Linking these records reconstructs the chronological
progression of each engagement, connecting task
characteristics and evolving work histories to
subsequently realized human effort. Figure~\ref{fig:narrative_examples} illustrates how
professional narratives describe task complexity,
completed activities, and unresolved dependencies,
providing potential signals of remaining human effort.

\subsection{Scale and Distinctive Characteristics}
\label{sec:data_characteristics}

The dataset covers 39,522 legal matters,
2.58 million timecards, and 3.11 million
person-hours.
EFFORT-Bench offers three distinctive properties.
First, its forecasting targets reflect
\emph{observed human labor}, rather than synthetic
difficulty scores or hypothetical durations.
Second, it combines \emph{structured and textual
evidence}, enabling comparisons between numerical
progress indicators and natural-language narratives.
Third, its longitudinal structure supports
\emph{multiple information states} for the same
task while preserving a fixed future-work target.
These properties enable controlled evaluation of
evolving task-specific evidence utilization.

\subsection{Prospective Effort Forecasting}
\label{sec:forecast_construction}

Each legal matter serves as a prediction unit.
Given information through day 30,
models forecast total team person-hours
during days 31--365:
\begin{equation}
Y_i =
\sum_{j \in \mathcal{J}_i}
h_{ij}\,
\mathbb{I}(30 < t_{ij} \leq 365),
\label{eq:future_effort}
\end{equation}
where $\mathcal{J}_i$ denotes matter $i$'s
timecard entries, $h_{ij}$ represents recorded
person-hours, and $t_{ij}$ measures days since
matter opening.

Models predict the 10th, 50th, and 90th percentiles
of future effort to evaluate probabilistic accuracy
and calibration. Fixed outcomes across information
states and matched perturbations enable assessment
of task-specific evidence utilization.
Section~\ref{sec:benchmark} details
the evaluation protocol.

\subsection{Evaluation Sample and Validation}
\label{sec:evaluation_sample}

Our primary evaluation comprises 1,000 held-out
matters from 681 clients, containing 75,476
timecard entries and 84,915.4 recorded team
person-hours within the one-year evaluation
window. This common test set supports comparisons
across 12 LLMs and 10 non-LLM baselines.
Reconstructing future effort from timestamped
timecards exactly reproduces the frozen labels
for all 1,000 test matters. Recorded hours
correlate strongly with billed amounts within
currency (Spearman $\rho=0.984$) and team size
($\rho=0.79$). Across 20 baselines, forecast
errors exhibit no significant association with
effective hourly rates after Holm correction.
These checks support the validity of recorded
effort labels for prospective forecasting.

\section{Benchmark Setting}
\label{sec:benchmark}

\subsection{Baseline Models}
\label{sec:baselines}

We evaluate 22 baselines, including 12 LLMs and 10 non-LLM methods. The LLMs comprise four \emph{commercial models} (GPT-5.5, \citealp{openai2026gpt55}; Gemini 3.1 Flash-Lite, \citealp{deepmind2026gemini31flashlite}; GPT-4o-mini, \citealp{openai2024gpt4omini}; and Claude Haiku 5.5, \citealp{anthropic2026haiku55}), six \emph{open-weight models} (Qwen3-8B and Qwen3-32B, \citealp{qwen2025qwen3}; Gemma-3-27B, \citealp{gemma2025gemma3}; GPT-oss-20B, \citealp{openai2025gptoss}; Llama-3.3-70B, \citealp{llama2024herd}; and Mistral-7B, \citealp{jiang2023mistral}), and two \emph{legal-domain models} (GLM-5.3-FlashX-Legal, \citealp{zai2026glm53legal}; and SaulLM-7B, \citealp{colombo2024saullm7b}).  The non-LLM baselines include five \emph{supervised methods} (linear quantile regression, \citealp{koenker1978regression}; LightGBM, \citealp{ke2017lightgbm}; CatBoost, \citealp{prokhorenkova2018catboost}; a two-stage hurdle model, \citealp{cragg1971statistical}; and TF-IDF text prediction, \citealp{salton1988term}); one \emph{retrieval-based method} ($k$-nearest neighbors, $k=20$); and four \emph{simple baselines} (hierarchical prior, progress extrapolation, timing-only, and composition-only models).
These comparisons assess whether LLMs
provide predictive gains beyond conventional
statistical and machine learning approaches.

\providecolor{etbest}{HTML}{F4CCCC}
\providecolor{etsecond}{HTML}{D9EAF7}
\begin{table*}[!t]
\centering
\caption{Forecasting performance across information states. Mean pinball loss (hours; lower is better) for LLMs (left)
and non-LLM baselines (right).
A: baseline; H: historical progress; T: timing;
K: matter composition; B: structured information;
C: structured information with narratives.
Red and blue highlight the best and second-best results
within each panel and state.
\textit{n/a}: unavailable inputs; --: inapplicable configurations.Full names in Appendix~\ref{app:model_abbreviations}.}
\label{tab:forecasting}
\fontsize{9.5}{11.5}\selectfont
\setlength{\tabcolsep}{2.0pt}
\renewcommand{\arraystretch}{1.0}
\begin{tabular}{@{}l*{6}{r}>{\hspace{4pt}}l*{6}{r}}
\toprule
\textbf{Model} & \textbf{A} & \textbf{H} & \textbf{T} & \textbf{K} & \textbf{B} & \textbf{C} & \textbf{Model} & \textbf{A} & \textbf{H} & \textbf{T} & \textbf{K} & \textbf{B} & \textbf{C} \\
\cmidrule(r){1-7}\cmidrule(l){8-14}
\multicolumn{7}{@{}l}{\textit{Commercial LLMs}} & \multicolumn{7}{>{\hspace{4pt}}l}{\textit{Supervised ML}} \\
GPT-5.5 & \cellcolor{etbest}\textbf{26.49} & \cellcolor{etbest}\textbf{21.94} & \cellcolor{etbest}\textbf{20.77} & \cellcolor{etbest}\textbf{21.68} & \cellcolor{etbest}\textbf{20.37} & \cellcolor{etbest}\textbf{19.62} & Linear QR & \cellcolor{etsecond}\textbf{23.64} & \cellcolor{etsecond}\textbf{21.67} & \cellcolor{etsecond}\textbf{21.10} & \cellcolor{etsecond}\textbf{21.76} & \cellcolor{etsecond}\textbf{21.23} & 21.23 \\
Gemini 3.1 FL & 32.13 & 29.39 & 23.58 & 29.14 & 24.19 & 21.33 & LightGBM & 23.89 & 22.17 & 21.54 & 22.16 & 21.53 & 21.53 \\
GPT-4o-mini & 48.33 & 27.36 & 24.21 & 26.52 & 24.76 & 25.83 & CatBoost & \cellcolor{etbest}\textbf{23.63} & \cellcolor{etbest}\textbf{21.41} & \cellcolor{etbest}\textbf{20.48} & \cellcolor{etbest}\textbf{21.66} & \cellcolor{etbest}\textbf{20.54} & \cellcolor{etbest}\textbf{20.54} \\
Claude Haiku & \cellcolor{etsecond}\textbf{27.28} & \cellcolor{etsecond}\textbf{23.21} & 22.55 & \cellcolor{etsecond}\textbf{22.93} & 22.23 & 21.12 & Hurdle & \textit{n/a} & -- & 21.34 & -- & 21.35 & 21.35 \\
\multicolumn{7}{@{}l}{\textit{Open-Weight LLMs}} & TF-IDF text & 23.87 & 23.87 & 23.87 & 23.87 & 21.35 & \cellcolor{etsecond}\textbf{21.20} \\
Qwen3-8B & 35.23 & 25.10 & 26.46 & 26.23 & 26.66 & 27.12 &  &  &  &  &  &  &  \\
Qwen3-32B & 36.03 & 24.58 & 24.28 & 25.15 & 24.26 & 24.20 & \multicolumn{7}{>{\hspace{4pt}}l}{\textit{Retrieval Baselines}} \\
Gemma-3-27B & 39.42 & 30.63 & 26.53 & 30.35 & 28.06 & 28.14 & kNN ($k{=}20$) & 25.75 & 23.38 & 22.63 & 23.09 & 22.64 & 22.63 \\
GPT-oss-20B & 58.46 & 45.90 & 29.03 & 55.93 & 34.17 & 37.10 &  &  &  &  &  &  &  \\
Llama-3.3-70B & 66.43 & 25.59 & \cellcolor{etsecond}\textbf{21.95} & 26.50 & 24.09 & 26.00 & \multicolumn{7}{>{\hspace{4pt}}l}{\textit{Simple Baselines}} \\
Mistral-7B & 350.93 & 139.90 & 118.33 & 121.81 & 140.61 & 96.71 & Hier.\ prior & 24.63 & 24.63 & 24.63 & 24.63 & 24.63 & 24.63 \\
\multicolumn{7}{@{}l}{\textit{Legal LLMs}} & Progress & \textit{n/a} & 22.48 & 21.71 & 22.48 & 21.71 & 21.71 \\
GLM Legal & 29.91 & 26.71 & 23.06 & 25.04 & \cellcolor{etsecond}\textbf{22.01} & \cellcolor{etsecond}\textbf{19.63} & Timing-only & -- & -- & 21.16 & -- & -- & -- \\
SaulLM-7B & 30.93 & 30.93 & 31.75 & 31.14 & 31.60 & 36.44 & Comp.-only & -- & -- & -- & 21.79 & -- & -- \\
\bottomrule
\end{tabular}
\end{table*}

\subsection{Benchmark Input Design}
\label{sec:input_design}

We define six information states:
baseline (A) provides opening characteristics;
historical progress (H) adds early work progress;
timing (T) and matter composition (K) introduce activity timing and
work composition, respectively;
structured information (B) provides structured work records;
and structured information with narratives (C) adds natural-language narratives.
All states predict future team person-hours
during days 31--365, using only information
available through day 30.
LLMs receive standardized instructions,
state-specific evidence, and an output
schema requiring three effort quantiles
($q_{0.1}$, $q_{0.5}$, $q_{0.9}$).
Non-LLM baselines use corresponding features.
Figure~\ref{fig:prompt_C} in the Appendix presents
prompts across domains, and
Figures~\ref{fig:prompt_C_vs_CS_legal}
and~\ref{fig:prompt_C_vs_CS_software} illustrate
matched-donor narrative substitution with
other information unchanged.

To evaluate task-specific evidence grounding,
we introduce matched perturbations
with fixed future outcomes.
BS replaces structured records with donor
records, CS substitutes donor narratives,
and N provides length-matched neutral text.
Four predefined contrasts (B--BS, C--CS,
C--N, and C--B) assess model benefits from
correct or additional evidence rather than
sensitivity to context.

\subsection{Evaluation Metrics}
\label{sec:metrics}

Our primary metric is mean pinball loss
across the three forecast quantiles,
a proper scoring rule for probabilistic
prediction. Lower values indicate better accuracy.
We also report \emph{median absolute log ratio}
(MdALR) for multiplicative median-forecast error
on positive-outcome matters;
\emph{Spearman correlation} for instance-specific
effort ranking; and \emph{80\% interval coverage}
for uncertainty calibration.
Evidence-grounding effects are paired pinball
loss differences between altered and correct
evidence conditions.
Positive values indicate lower loss with correct
evidence.
We report 95\% paired client-cluster bootstrap
confidence intervals and Holm-adjusted
significance tests.
All primary comparisons use the same frozen
1,000-matter test set.

\section{Benchmark Results}
\label{sec:results}

We evaluate EFFORT-Bench across forecasting
accuracy, evidence grounding, instance-specific
discrimination, and uncertainty reliability.
Table~\ref{tab:forecasting} summarizes results,
while later analyses examine
capabilities beyond aggregate accuracy.

\begin{figure*}[!t]
    \centering
    \includegraphics[width=0.87\textwidth,height=12.8cm]{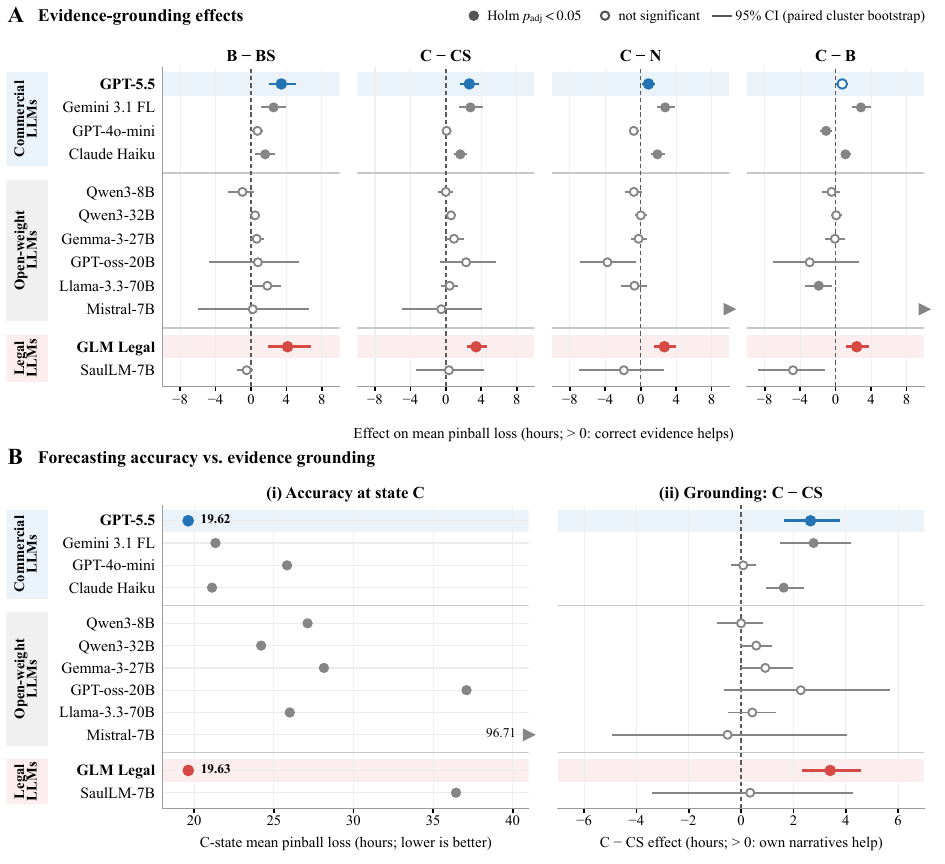}
\caption{Evidence grounding and forecasting accuracy.
(A) Grounding effects: B--BS (structured records),
C--CS (swapped narratives), C--N (neutral narratives),
and C--B (narrative inclusion).
Positive values favor correct evidence.
Bars show 95\% bootstrap CIs; filled markers denote
Holm-adjusted $p<0.05$.
(B) C-state loss and C--CS grounding effects for 12 LLMs.
Arrows indicate out-of-range values.}
    \label{fig:grounding_reliability}
\end{figure*}

\subsection{Forecasting Performance Across
Information States}
\label{sec:forecast_results}

Table~\ref{tab:forecasting} shows that relative forecasting performance varies across information states. CatBoost leads under baseline, historical progress, timing, and matter composition, whereas GPT-5.5 leads under structured information and structured information with narratives.
GPT-5.5 achieves the lowest pinball loss under structured information with narratives, followed closely by GLM Legal.
\textit{\uline{Supervised methods remain competitive, including CatBoost, TF-IDF text prediction, and linear quantile regression.}}
Performance varies across domain-specialized models: GLM Legal performs strongly, whereas SaulLM-7B incurs 36.44-hour loss. The predictive value of additional information varies across models.
GPT-5.5 improves from 26.49 hours under baseline to 19.62
under structured information with narratives.
However, moving from structured information to structured information with narratives increases loss for six of twelve LLMs, and only half achieve their lowest loss under structured information with narratives.

\subsection{Forecasting Accuracy Does Not
Imply Evidence Grounding}
\label{sec:grounding_results}

Similar forecasting accuracy can conceal different evidence-use patterns (Figure \ref{fig:grounding_reliability}; Appendix Table \ref{tab:grounding}). GPT-5.5 achieves the lowest loss under structured information with narratives and benefits from correct structured records and narratives, but narrative inclusion provides no significant incremental gain. GLM Legal achieves comparable accuracy, with significant benefits across all four contrasts: B--BS, C--CS, C--N, and C--B. Despite higher forecasting loss, Gemini exhibits larger estimated benefits than GPT-5.5 across all three narrative contrasts. \textit{\uline{Forecasting accuracy and evidence grounding thus capture distinct aspects of predictive capability.}}

Evidence benefits vary across models.
Narratives improve forecasts for GLM Legal
and Claude Haiku,
but significantly worsen GPT-4o-mini.
Several open-weight models show no significant
narrative benefit.
Traditional methods also use correct evidence:
CatBoost exhibits a significant B--BS effect.
However, evidence sensitivity need not imply
reliable grounding.
Mistral-7B exhibits large, significant C--N
and C--B effects, yet
severe overprediction yields 96.71-hour loss under structured information with narratives. Exploratory results further show that large forecast
changes under narrative perturbations do not
necessarily correspond to large predictive
degradation (Figure~\ref{fig:evidence_sensitivity}).

To assess linguistic evidence use, we evaluate
four LLMs using matched-donor substitution,
dissimilar-donor substitution, word-order shuffling,
and content-word masking.
In Legal, correct narratives reduce pooled loss
by 11.2\%, 11.4\%, 2.5\%, and 7.5\%, respectively,
versus corresponding perturbations
(Figure~\ref{fig:evidence_perturbation};
Appendix Table~\ref{tab:perturbation_results}).
The word-order effect survives Holm correction
($p=0.020$), suggesting predictive information
in narrative structure beyond individual words. In Software, these improvements are
6.4\%, 7.5\%, 2.9\%, and 7.7\%.
However, the word-order effect is not Holm-significant
($p=0.29$), and dissimilar-donor substitution
does not differ significantly from matched-donor
substitution in either domain.
Models thus benefit from correct narratives but
inconsistently exploit linguistic structure
across domains. Model-level results reveal heterogeneous
benefits from lexical content and word order,
suggesting different evidence-use
patterns (Figure~\ref{fig:perturbation_by_model}).

\subsection{Beyond Task-Category Priors:
Instance-Specific Forecasting Skill}
\label{sec:instance_skill}

Accurate forecasts may reflect task-category priors rather than individual task characteristics. To isolate instance-specific skill, we compare observed Spearman correlations with permutation references that shuffle predictions within practice-area $\times$ early-activity groups, preserving category information while disrupting instance alignment.

\begin{figure}[!t]
    \centering
    \includegraphics[width=\columnwidth]
    {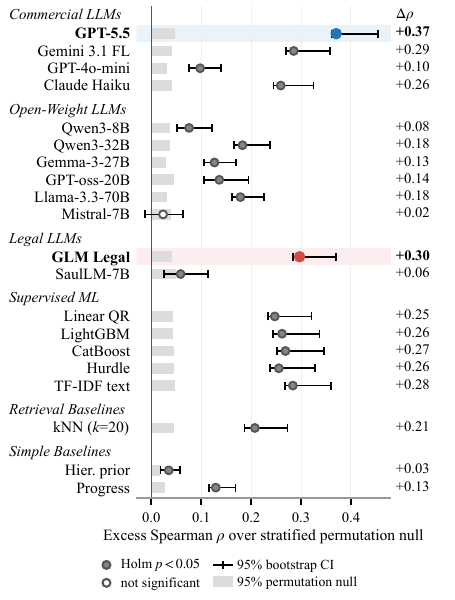}

\caption{Instance-specific forecasting skill beyond
task-category priors. Excess Spearman correlation
over stratified permutation controls.
Whiskers show 95\% bootstrap CIs; gray bars denote
the permutation null; filled markers indicate
Holm-adjusted $p<0.05$.}

    \label{fig:instance_skill}
\end{figure}

As shown in Figure~\ref{fig:instance_skill} and Appendix Table \ref{tab:robustness}, \textit{\uline{19 of 20 baselines significantly outperform their permutation controls}} (Holm-adjusted $p \leq 0.02$). GPT-5.5 achieves an observed correlation of 0.65, yielding excess skill of +0.37. GLM Legal and Gemini 3.1 Flash-Lite achieve gains of +0.30 and +0.29, respectively. Notably, instance-specific skill is not exclusive to frontier LLMs. TF-IDF text prediction achieves excess correlation of +0.28, comparable to several strong LLMs. In contrast, Mistral-7B gains only +0.02 and does not significantly outperform its permutation reference. These results demonstrate that instance-specific forecasting skill varies substantially across model families.

\providecolor{etbest}{HTML}{F4CCCC}
\providecolor{etsecond}{HTML}{D9EAF7}
\begin{table*}[!t]
\centering
\caption{Cross-domain capabilities of the same LLMs. Forecast skill: reduction in pinball loss relative to the hierarchical prior; excess ranking skill: Spearman correlation above a within-stratum permutation null; own vs.\ donor narrative: reduction in pinball loss with the case's own narratives instead of a matched donor's (higher is better throughout). Red/blue: best/second-best among the ten general-purpose LLMs; legal-domain LLMs are not ranked. $^{\dagger}$Holm-adjusted $p<0.05$. CIs and methods: Appendix Table~\ref{tab:cross_domain_ci}.}
\label{tab:cross_domain}
\fontsize{9.5}{11.0}\selectfont
\setlength{\tabcolsep}{4.0pt}
\renewcommand{\arraystretch}{0.95}
\begin{tabular}{@{}p{65.0pt}*{6}{>{\raggedleft\arraybackslash}p{57.04pt}}@{}}
\toprule
 & \multicolumn{2}{c}{Forecast skill vs.\ prior (\%)} & \multicolumn{2}{c}{Excess ranking skill ($\Delta\rho$)} & \multicolumn{2}{c}{Own vs.\ donor narrative (\%)} \\
\cmidrule(lr){2-3}\cmidrule(lr){4-5}\cmidrule(l){6-7}
Model & Legal & Software & Legal & Software & Legal & Software \\
\midrule
\multicolumn{7}{@{}l}{\textit{Commercial LLMs}} \\
GPT-5.5 & \cellcolor{etbest}\textbf{20.4} & \cellcolor{etbest}\textbf{$-$0.3} & \cellcolor{etbest}\textbf{0.37$^{\dagger}$} & \cellcolor{etsecond}\textbf{0.23$^{\dagger}$} & \cellcolor{etbest}\textbf{11.9$^{\dagger}$} & \cellcolor{etsecond}\textbf{5.4} \\
Gemini 3.1 FL & 13.4 & $-$30.6 & \cellcolor{etsecond}\textbf{0.29$^{\dagger}$} & 0.20$^{\dagger}$ & \cellcolor{etsecond}\textbf{11.5$^{\dagger}$} & 3.8 \\
GPT-4o-mini & $-$4.8 & $-$41.5 & 0.10$^{\dagger}$ & 0.16$^{\dagger}$ & 0.3 & \cellcolor{etbest}\textbf{7.0} \\
Claude Haiku & \cellcolor{etsecond}\textbf{14.3} & \cellcolor{etsecond}\textbf{$-$7.1} & 0.26$^{\dagger}$ & \cellcolor{etbest}\textbf{0.24$^{\dagger}$} & 7.2$^{\dagger}$ & 2.9 \\
\addlinespace[2pt]
\multicolumn{7}{@{}l}{\textit{Open-Weight LLMs}} \\
Qwen3-8B & $-$10.1 & $-$22.1 & 0.08$^{\dagger}$ & 0.03 & 0.0 & 1.5 \\
Qwen3-32B & 1.8 & $-$22.7 & 0.18$^{\dagger}$ & 0.20$^{\dagger}$ & 2.3 & $-$7.1 \\
Gemma-3-27B & $-$14.2 & $-$26.0 & 0.13$^{\dagger}$ & 0.18$^{\dagger}$ & 3.2 & 0.2 \\
GPT-oss-20B & $-$50.6 & $-$104.6 & 0.14$^{\dagger}$ & 0.14$^{\dagger}$ & 5.8 & 0.0 \\
Llama-3.3-70B & $-$5.5 & $-$18.8 & 0.18$^{\dagger}$ & 0.16$^{\dagger}$ & 1.6 & $-$1.3 \\
Mistral-7B & $-$292.6 & $-$85.6 & 0.02 & 0.15$^{\dagger}$ & $-$0.5 & $-$7.3 \\
\addlinespace[2pt]
\multicolumn{7}{@{}l}{\textit{Legal-Domain LLMs (not ranked)}} \\
GLM Legal & 20.3 & $-$5.2 & 0.30$^{\dagger}$ & 0.24$^{\dagger}$ & 14.8$^{\dagger}$ & 4.1 \\
SaulLM-7B & $-$47.9 & $-$26.1 & 0.06$^{\dagger}$ & $-$0.03 & 0.9 & $-$0.8 \\
\midrule
\multicolumn{7}{@{}p{455.24pt}@{}}{\fontsize{9.0}{10.8}\selectfont Pre-specified coupling transfer (10 general-purpose LLMs; Spearman of forecast skill and narrative grounding):\newline $\rho_{L}=0.67$ [$-$0.17, 0.99], $\rho_{SW}=0.26$ [$-$0.57, 0.89], $\Delta\rho=-0.41$ [$-$1.20, 0.60]; \emph{inconclusive}.} \\
\bottomrule
\end{tabular}
\end{table*}

\subsection{Forecast Reliability and
Failure Modes}
\label{sec:reliability_results}

Beyond accuracy and grounding, EFFORT-Bench
assesses uncertainty calibration, work continuation,
selective prediction, and robustness
(Appendix Table A1; Figure A1).

\textit{\uline{Strong forecasts need not yield calibrated uncertainty.}}
GPT-5.5 achieves the highest LLM Spearman
correlation, while GLM Legal achieves the
lowest LLM median absolute log ratio.
Yet their empirical 80\% interval coverages are
only 0.736 and 0.580.
GPT-oss-20B and SaulLM-7B undercover more severely,
whereas Llama-3.3-70B overcovers.
SaulLM-7B also produces all-zero quantiles for
93.9\% of valid predictions under structured information with narratives, illustrating
that syntactic validity can conceal degenerate forecasts.

Calibration errors are asymmetric.
Several models systematically overpredict:
realized hours fall below the predicted 10th
percentile for $60\%$ of Gemma-3-27B, $58\%$ of
Mistral-7B, and $53\%$ of GPT-4o-mini forecasts.
Conversely, GPT-5.5's $23\%$ upper-tail miss rate
indicates underprediction.
Coverage alone thus cannot characterize reliability
(Appendix Table~\ref{tab:reliability};
Figure~\ref{fig:tail_calibration_s4}). Forecasts also capture work-continuation signals.
Using median forecasts, GPT-5.5 achieves 0.83
continuation AUROC, followed by TF-IDF
and CatBoost.
The 10th percentile improves continuation
discrimination for 9 of 20 baselines, whereas
the 90th never outperforms the median.
However, zero 10th-percentile forecasts identify
zero-work matters with at most 0.47 precision,
distinguishing continuation ranking from
zero-outcome prediction
(Appendix Table~\ref{tab:reliability}).

Uncertainty signals for selective prediction
vary in usefulness.
Under scale-free risk, relative interval-width
abstention significantly improves risk--coverage
performance for 9 baselines, while
cross-LLM disagreement benefits 10 LLMs.
However, interval-based abstention significantly
harms 5 baselines.
GPT-5.5 benefits from its own interval width
but not cross-model disagreement, indicating
variable uncertainty-signal reliability
(Appendix Table~\ref{tab:abstention-shift};
Figure~\ref{fig:tail_calibration_s4}).

Distribution shift further challenges reliability.
All 20 baselines incur higher scale-free errors
on rare-vocabulary matters .
Rare practice groups particularly affect
Gemma-3-27B and Mistral-7B,
while calendar comparisons reveal no systematic
drift within 2017 (Appendix Table~\ref{tab:abstention-shift}).

\subsection{Cross-Domain Capability Evaluation}
\label{sec:cross_domain}

Table~\ref{tab:cross_domain} compares
forecasting accuracy, instance-specific
ranking, and narrative grounding across
legal and software tasks.
Most models retain significant instance-specific
ranking skill in Software, yet no LLM outperforms
the hierarchical prior in overall pinball loss.
This divergence suggests that distinguishing
relative task effort does not necessarily
translate into accurate absolute forecasts.
Four LLMs exhibit significant model-level benefits
from correct over matched-donor narratives in Legal,
whereas none does in Software after Holm correction
(Figure~\ref{fig:cross_domain_transfer}).
However, evidence for the cross-domain transfer
of the association between forecasting accuracy
and narrative grounding remains inconclusive
(Appendix~\ref{app:cross_domain}).
Together, these results highlight the importance
of evaluating forecasting accuracy, instance-specific
ranking, and evidence grounding separately
across domains.

\subsection{Human Expert Forecasting and
Human--AI Complementarity}
\label{sec:human_experts}

To provide a human reference point, we conduct
an exploratory evaluation with three legal
experts on 60 held-out matters from 53 clients.
Experts forecast future effort at matter opening
(baseline) and after observing the first 30 days
of work (structured information with narratives).
We aggregate forecasts using the per-quantile median
(Appendix Table~\ref{tab:human-vs-ai}). Under baseline, the human ensemble and GPT-5.5
perform comparably relative to the hierarchical prior.
Under structured information with narratives, respective skills rise to $+45.9\%$
and $+2.2\%$.
Human ensemble loss decreases by $49.3\%$
between stages, versus $5.6\%$ for GPT-5.5.
These exploratory findings suggest potential
differences in how experts and LLMs benefit from
evolving task information
(Figure~\ref{fig:human_information_gain};
Appendix Table~\ref{tab:human-contrasts}). We further examine potential human--AI
forecast complementarity.
A fixed 50/50 average of human and GPT-5.5
quantile forecasts achieves $+32.8\%$ pinball skill
under structured information with narratives relative to the hierarchical prior
(95\% CI: $[6.3,39.1]$).
Although not outperforming the human ensemble's
point estimate, this combination illustrates
EFFORT-Bench's utility for evaluating human--AI
forecasting strategies
(Figure~\ref{fig:human_ai_complementarity}).

\section{Conclusions}
We introduce EFFORT-Bench, a benchmark for information-conditional human-effort forecasting from evolving records.
Evaluating 12 LLMs and 10 non-LLM baselines yields three core takeaways for AI anticipating human work. First, aggregate accuracy hides distinct capabilities: similarly accurate models differ sharply in evidence grounding, and strong ranking does not ensure calibrated absolute forecasts across domains. Second, richer context does not reliably help: narratives degrade half of evaluated LLMs, while supervised methods stay competitive with frontier models, showing that evidence integration matters beyond scale.
Third, uncertainty reliability remains a key bottleneck: top forecasters suffer asymmetric calibration errors and inconsistent abstention, whereas exploratory expert comparisons highlight the promise of human--AI combinations.

\clearpage
\section*{Limitations}

EFFORT-Bench is constructed from a single
international law firm, which may limit
generalizability across organizations,
professions, and work practices.
Recorded person-hours capture realized
human labor rather than intrinsic task
difficulty, and may reflect staffing
decisions and organizational practices.
Moreover, while controlled evidence
perturbations assess whether models benefit
from task-specific information, they do
not establish causal reasoning or reveal
models' internal decision processes.
Finally, the benchmark evaluates forecasting
rather than downstream
improvements in agent planning or
human--AI collaboration.

\section*{Ethics Statement}

EFFORT-Bench is constructed from anonymized administrative records of an international law firm (Firm A) and publicly available, de-identified software issue records from JOSSE. To protect client confidentiality, attorney--client privilege, and personal privacy, identifying entities in legal records and narratives are removed or masked (e.g., via \texttt{[MASK]} tokens) prior to evaluation, and all illustrative legal examples in the paper are synthetic. The exploratory human-expert evaluation involved three consenting legal professionals assessing de-identified matters without collecting personally identifiable participant data. EFFORT-Bench is intended solely for research on prospective effort forecasting and human--AI collaboration; it should not be used for automated employee monitoring, punitive individual performance evaluation, or unsupervised operational staffing decisions.

\bibliography{custom}

\clearpage

\appendix

\setcounter{table}{0}
\renewcommand{\thetable}{A\arabic{table}}

\setcounter{figure}{0}
\renewcommand{\thefigure}{A\arabic{figure}}
\section{License}
EFFORT-Bench is released under Apache-2.0 license. EFFORT-Bench provides the dataset, evaluation protocols, baseline implementations, and scoring scripts through its public repository. The released resources enable independent researchers to reproduce the benchmark results and evaluate additional models under the same experimental conditions. 
\section{AI Usage}

In this paper, AI was utilized solely for grammar and stylistic refinement.

\section{Model Names and Abbreviations}
\label{app:model_abbreviations}

Table~\ref{tab:forecasting} uses the following abbreviations:
GPT-5.5 (OpenAI GPT-5.5);
Gemini 3.1 FL (Google Gemini 3.1 Flash-Lite);
GPT-4o-mini (OpenAI GPT-4o-mini);
Qwen3-8B (Qwen3 8B);
Qwen3-32B (Qwen3 32B);
Gemma-3-27B (Gemma 3 27B Instruction-Tuned);
GPT-oss-20B (OpenAI gpt-oss-20b);
GLM Legal (GLM-5.3-FlashX-Legal);
SaulLM-7B (Saul-7B-Instruct-v1);
Linear QR (Linear Quantile Regression);
LightGBM (Light Gradient Boosting Machine);
CatBoost (Categorical Boosting);
Hurdle (Two-Stage Hurdle Model);
TF-IDF text (Supervised Text Model using TF-IDF features);
Hier. prior (Hierarchical Prior);
Progress (Progress Extrapolation);
Timing-only (Timing-Only Control);
Comp.-only (Composition-Only Control);
kNN ($k=20$) ($k$-Nearest-Neighbor Retrieval).

\section{Forecast Reliability and Evidence-Grounding Diagnostics}
\label{app:forecast_diagnostics}

\begin{figure}[t]
    \centering
    \includegraphics[width=\columnwidth]{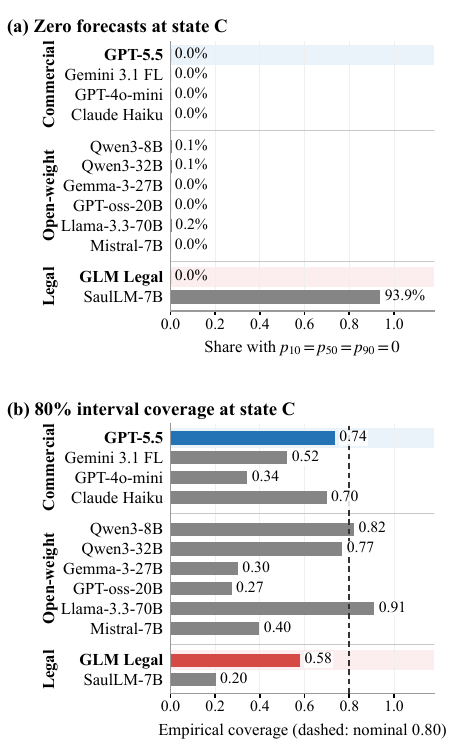}
    \caption{Forecast failure modes and calibration.
    (a) Share of valid forecasts with all predicted
    quantiles equal to zero.
    (b) Empirical coverage of nominal 80\% prediction
    intervals at state C (dashed line: 0.80).}
    \label{fig:failure_modes}
\end{figure}

Figure~\ref{fig:failure_modes} examines two
forecast reliability dimensions: degenerate
zero-hour predictions and interval calibration.
Despite producing valid outputs, SaulLM-7B
predicts zero hours for 93.9\% of cases,
while several models substantially under-cover
their nominal 80\% prediction intervals.

\begin{figure*}[t]
    \centering
    \includegraphics[width=0.85\textwidth]{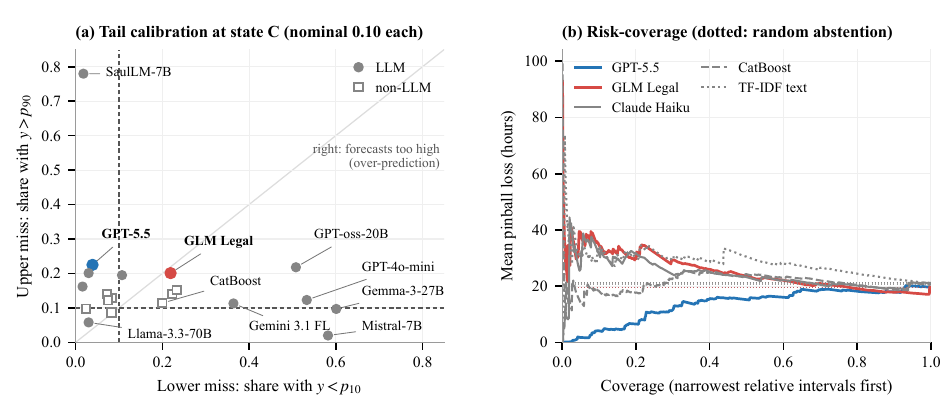}
    \caption{Forecast reliability and selective prediction.
    (a) Tail-calibration asymmetry across models.
    (b) Risk--coverage curves under uncertainty-based abstention.}
    \label{fig:tail_calibration_s4}
\end{figure*}

\section{Additional Forecasting Metrics}
\label{app:additional_metrics}

Table~\ref{tab:additional-metrics} complements the
main forecasting results by reporting three additional
evaluation dimensions: point-estimation error (MdALR),
task-level discrimination (Spearman correlation), and
uncertainty calibration (80\% interval coverage).
The results reveal substantial variation across models:
strong pinball performance does not necessarily imply
well-calibrated uncertainty estimates or strong
task-level discrimination.
Table~\ref{tab:grounding} provides the
full numerical results underlying the
evidence-grounding analysis in Figure~\ref{fig:grounding_reliability},
including effect estimates, confidence intervals,
and Holm-adjusted significance.
The table also extends the comparison to non-LLM
baselines, revealing that structured evidence
can improve forecasting beyond LLMs.
However, large grounding effects do not
necessarily imply accurate or calibrated forecasts.

\providecolor{etbest}{HTML}{F4CCCC}
\providecolor{etsecond}{HTML}{D9EAF7}
\begin{table}[!t]
\centering
\caption{Additional forecasting metrics at State C.
Pinball and MdALR are lower-is-better; Spearman
is higher-is-better. Coverage reports the share
of outcomes within the nominal 80\% interval.
Red and blue indicate the best and second-best
values within LLM and non-LLM groups.}
\label{tab:additional-metrics}
\vspace{4pt}
\small
\setlength{\tabcolsep}{2.5pt}
\renewcommand{\arraystretch}{0.9}
\resizebox{\columnwidth}{!}{%
\begin{tabular}{@{}lrrrr}
\toprule
\textbf{Model} & \textbf{Pinball}\,$\downarrow$ & \textbf{MdALR}\,$\downarrow$ & \textbf{Spearman}\,$\uparrow$ & \textbf{Coverage 80\%} \\
\midrule
\multicolumn{5}{@{}l}{\textit{Commercial LLMs}} \\
GPT-5.5 & \cellcolor{etbest}\textbf{19.62} & 1.20 & \cellcolor{etbest}\textbf{0.65} & 0.736 \\
Gemini 3.1 FL & 21.33 & 1.08 & 0.56 & 0.523 \\
GPT-4o-mini & 25.83 & 1.30 & 0.41 & 0.344 \\
Claude Haiku & 21.12 & \cellcolor{etsecond}\textbf{1.05} & 0.56 & 0.698 \\
\midrule
\multicolumn{5}{@{}l}{\textit{Open-Weight LLMs}} \\
Qwen3-8B & 27.12 & 1.38 & 0.35 & \cellcolor{etbest}\textbf{0.822} \\
Qwen3-32B & 24.20 & 1.20 & 0.46 & \cellcolor{etsecond}\textbf{0.769} \\
Gemma-3-27B & 28.14 & 1.38 & 0.41 & 0.302 \\
GPT-oss-20B & 37.10 & 1.39 & 0.32 & 0.274 \\
Llama-3.3-70B & 26.00 & 1.31 & 0.49 & 0.912 \\
Mistral-7B & 96.71 & 2.89 & 0.11 & 0.398 \\
\midrule
\multicolumn{5}{@{}l}{\textit{Legal LLMs}} \\
GLM Legal & \cellcolor{etsecond}\textbf{19.63} & \cellcolor{etbest}\textbf{1.01} & \cellcolor{etsecond}\textbf{0.59} & 0.580 \\
SaulLM-7B & 36.44 & 4.73 & 0.07 & 0.202 \\
\midrule
\multicolumn{5}{@{}l}{\textit{Supervised ML}} \\
Linear QR & 21.23 & 1.20 & 0.55 & 0.830 \\
LightGBM & 21.53 & 1.12 & 0.55 & 0.637 \\
CatBoost & \cellcolor{etbest}\textbf{20.54} & 1.17 & \cellcolor{etsecond}\textbf{0.56} & 0.686 \\
Hurdle & 21.35 & \cellcolor{etsecond}\textbf{1.11} & 0.54 & \cellcolor{etsecond}\textbf{0.788} \\
TF-IDF text & \cellcolor{etsecond}\textbf{21.20} & \cellcolor{etbest}\textbf{1.10} & \cellcolor{etbest}\textbf{0.58} & 0.615 \\
\midrule
\multicolumn{5}{@{}l}{\textit{Retrieval Baselines}} \\
kNN ($k{=}20$) & 22.63 & 1.26 & 0.46 & 0.787 \\
\midrule
\multicolumn{5}{@{}l}{\textit{Simple Baselines}} \\
Hier.\ prior & 24.63 & 1.34 & 0.23 & \cellcolor{etbest}\textbf{0.803} \\
Progress & 21.71 & 1.19 & 0.47 & 0.878 \\
Timing-only & -- & -- & -- & -- \\
Comp.-only & -- & -- & -- & -- \\
\bottomrule
\end{tabular}
}%
\end{table}

\begin{table*}[t]
\centering
\caption{Evidence Grounding Effects. Each entry is the mean pinball loss with swapped or weaker evidence minus the loss with the correct evidence (hours; positive: the correct evidence lowers the loss), with its 95\% paired client-cluster bootstrap interval (2,000 replicates; unadjusted). $^{*}$: Holm-adjusted $p<0.05$ (LLMs: per model across its contrast family; non-LLM baselines: protocol S1 families). B$-$BS: own vs.\ donor records; C$-$CS: own vs.\ donor narratives; C$-$N: narratives vs.\ length-matched neutral text; C$-$B: narratives added. n/a: the model does not use narratives; prior, progress and timing-/composition-only baselines have no grounding contrast. $n=1{,}000$ matters except Gemini 3.1 FL C$-$N 999; Llama-3.3-70B B$-$BS 998; SaulLM-7B C$-$CS 999, C$-$N 998, C$-$B 999. Mistral-7B's large C$-$N and C$-$B effects arise from severe over-prediction and do not indicate calibrated grounding.}
\label{tab:grounding}
\vspace{4pt}
\small
\setlength{\tabcolsep}{3pt}
\renewcommand{\arraystretch}{1.04}
\begin{tabular}{@{}lr@{\hspace{3pt}}lr@{\hspace{3pt}}lr@{\hspace{3pt}}lr@{\hspace{3pt}}l@{}}
\toprule
\textbf{Model} & \multicolumn{2}{c}{\textbf{B$-$BS}} & \multicolumn{2}{c}{\textbf{C$-$CS}} & \multicolumn{2}{c}{\textbf{C$-$N}} & \multicolumn{2}{c}{\textbf{C$-$B}} \\
\cmidrule(lr){2-3}\cmidrule(lr){4-5}\cmidrule(lr){6-7}\cmidrule(lr){8-9}
 & Effect & {\footnotesize 95\% CI} & Effect & {\footnotesize 95\% CI} & Effect & {\footnotesize 95\% CI} & Effect & {\footnotesize 95\% CI} \\
\midrule
\multicolumn{9}{@{}l}{\textit{Commercial LLMs}} \\
GPT-5.5 & +3.42$^{*}$ & {\footnotesize [1.99, 5.03]} & +2.65$^{*}$ & {\footnotesize [1.64, 3.76]} & +0.88$^{*}$ & {\footnotesize [0.18, 1.60]} & +0.75\phantom{$^{*}$} & {\footnotesize [0.05, 1.43]} \\
Gemini 3.1 FL & +2.55$^{*}$ & {\footnotesize [1.16, 3.91]} & +2.77$^{*}$ & {\footnotesize [1.49, 4.18]} & +2.76$^{*}$ & {\footnotesize [1.83, 3.85]} & +2.86$^{*}$ & {\footnotesize [1.84, 4.01]} \\
GPT-4o-mini & +0.73\phantom{$^{*}$} & {\footnotesize [0.08, 1.39]} & +0.08\phantom{$^{*}$} & {\footnotesize [$-$0.39, 0.56]} & $-$0.79\phantom{$^{*}$} & {\footnotesize [$-$1.35, $-$0.18]} & $-$1.07$^{*}$ & {\footnotesize [$-$1.72, $-$0.44]} \\
Claude Haiku & +1.61$^{*}$ & {\footnotesize [0.49, 2.72]} & +1.63$^{*}$ & {\footnotesize [0.95, 2.39]} & +1.88$^{*}$ & {\footnotesize [1.21, 2.71]} & +1.11$^{*}$ & {\footnotesize [0.57, 1.79]} \\
\midrule
\multicolumn{9}{@{}l}{\textit{Open-Weight LLMs}} \\
Qwen3-8B & $-$0.96\phantom{$^{*}$} & {\footnotesize [$-$2.60, 0.39]} & $-$0.00\phantom{$^{*}$} & {\footnotesize [$-$0.91, 0.85]} & $-$0.78\phantom{$^{*}$} & {\footnotesize [$-$1.74, 0.16]} & $-$0.46\phantom{$^{*}$} & {\footnotesize [$-$1.49, 0.49]} \\
Qwen3-32B & +0.47\phantom{$^{*}$} & {\footnotesize [$-$0.08, 1.05]} & +0.58\phantom{$^{*}$} & {\footnotesize [$-$0.02, 1.18]} & +0.00\phantom{$^{*}$} & {\footnotesize [$-$0.61, 0.67]} & +0.06\phantom{$^{*}$} & {\footnotesize [$-$0.54, 0.70]} \\
Gemma-3-27B & +0.65\phantom{$^{*}$} & {\footnotesize [$-$0.13, 1.44]} & +0.93\phantom{$^{*}$} & {\footnotesize [$-$0.01, 2.00]} & $-$0.24\phantom{$^{*}$} & {\footnotesize [$-$1.06, 0.68]} & $-$0.08\phantom{$^{*}$} & {\footnotesize [$-$1.17, 1.10]} \\
GPT-oss-20B & +0.78\phantom{$^{*}$} & {\footnotesize [$-$4.77, 5.42]} & +2.28\phantom{$^{*}$} & {\footnotesize [$-$0.66, 5.68]} & $-$3.76\phantom{$^{*}$} & {\footnotesize [$-$6.82, $-$0.53]} & $-$2.93\phantom{$^{*}$} & {\footnotesize [$-$7.06, 2.67]} \\
Llama-3.3-70B & +1.85\phantom{$^{*}$} & {\footnotesize [0.14, 3.43]} & +0.43\phantom{$^{*}$} & {\footnotesize [$-$0.52, 1.35]} & $-$0.71\phantom{$^{*}$} & {\footnotesize [$-$2.17, 0.72]} & $-$1.91$^{*}$ & {\footnotesize [$-$3.40, $-$0.43]} \\
Mistral-7B & +0.21\phantom{$^{*}$} & {\footnotesize [$-$6.02, 6.50]} & $-$0.52\phantom{$^{*}$} & {\footnotesize [$-$4.93, 4.07]} & +31.83$^{*}$ & {\footnotesize [26.46, 37.62]} & +43.90$^{*}$ & {\footnotesize [37.88, 50.17]} \\
\midrule
\multicolumn{9}{@{}l}{\textit{Legal LLMs}} \\
GLM Legal & +4.13$^{*}$ & {\footnotesize [1.92, 6.75]} & +3.41$^{*}$ & {\footnotesize [2.34, 4.59]} & +2.67$^{*}$ & {\footnotesize [1.47, 3.95]} & +2.38$^{*}$ & {\footnotesize [1.16, 3.77]} \\
SaulLM-7B & $-$0.48\phantom{$^{*}$} & {\footnotesize [$-$1.56, 0.21]} & +0.35\phantom{$^{*}$} & {\footnotesize [$-$3.40, 4.26]} & $-$1.91\phantom{$^{*}$} & {\footnotesize [$-$6.98, 2.65]} & $-$4.81\phantom{$^{*}$} & {\footnotesize [$-$8.75, $-$1.20]} \\
\midrule
\multicolumn{9}{@{}l}{\textit{Supervised ML}} \\
Linear QR & +2.32$^{*}$ & {\footnotesize [1.31, 3.44]} & \multicolumn{2}{c}{\textit{n/a}} & \multicolumn{2}{c}{\textit{n/a}} & \multicolumn{2}{c}{\textit{n/a}} \\
LightGBM & +1.35$^{*}$ & {\footnotesize [0.43, 2.26]} & \multicolumn{2}{c}{\textit{n/a}} & \multicolumn{2}{c}{\textit{n/a}} & \multicolumn{2}{c}{\textit{n/a}} \\
CatBoost & +2.22$^{*}$ & {\footnotesize [1.14, 3.42]} & \multicolumn{2}{c}{\textit{n/a}} & \multicolumn{2}{c}{\textit{n/a}} & \multicolumn{2}{c}{\textit{n/a}} \\
Hurdle & +1.53$^{*}$ & {\footnotesize [0.62, 2.47]} & \multicolumn{2}{c}{\textit{n/a}} & \multicolumn{2}{c}{\textit{n/a}} & \multicolumn{2}{c}{\textit{n/a}} \\
TF-IDF text & +1.35$^{*}$ & {\footnotesize [0.60, 2.12]} & +0.36$^{*}$ & {\footnotesize [0.06, 0.67]} & +0.75$^{*}$ & {\footnotesize [0.31, 1.27]} & +0.15\phantom{$^{*}$} & {\footnotesize [$-$0.23, 0.53]} \\
\midrule
\multicolumn{9}{@{}l}{\textit{Retrieval Baselines}} \\
kNN ($k{=}20$) & +1.14$^{*}$ & {\footnotesize [0.20, 2.11]} & \multicolumn{2}{c}{\textit{n/a}} & \multicolumn{2}{c}{\textit{n/a}} & \multicolumn{2}{c}{\textit{n/a}} \\
\bottomrule
\end{tabular}
\end{table*}

\begin{table*}[t]
\centering
\caption{Reliability at State C . AUROC: discrimination of a positive outcome (hours $>0$) by the p50 forecast, with 95\% client-cluster bootstrap interval; $^{*}$: Holm-adjusted $p<0.05$ against 0.5. Zero capture: share of the 173 zero-outcome matters with $p_{10}=0$; false zero: share of positive-outcome matters with $p_{50}=0$. Lower / upper miss: share of outcomes below $p_{10}$ / above $p_{90}$ (nominal 0.10 each). Width: median 80\% interval width (hours). LLMs output no continuation probability, so Brier scores are not defined. Non-LLM rows other than TF-IDF text use the prediction of their fit state (as in Table~\ref{tab:forecasting}); --: no C-state forecast. Post-hoc analysis of the frozen test predictions.}
\label{tab:reliability}
\vspace{4pt}
\small
\setlength{\tabcolsep}{4pt}
\renewcommand{\arraystretch}{1.03}
\begin{tabular}{@{}lr@{\hspace{3pt}}lrrrrr@{}}
\toprule
\textbf{Model} & \multicolumn{2}{c}{\textbf{AUROC} ($y>0$)} & \textbf{Zero} & \textbf{False} & \textbf{Lower} & \textbf{Upper} & \textbf{Width} \\
 & & {\footnotesize 95\% CI} & \textbf{capture} & \textbf{zero} & \textbf{miss} & \textbf{miss} & \textbf{(h)} \\
\midrule
\multicolumn{8}{@{}l}{\textit{Commercial LLMs}} \\
GPT-5.5 & 0.83$^{*}$ & {\footnotesize [0.80, 0.86]} & 0.94 & 0.09 & 0.04 & 0.23 & 22 \\
Gemini 3.1 FL & 0.75$^{*}$ & {\footnotesize [0.70, 0.79]} & 0.47 & 0.01 & 0.36 & 0.11 & 60 \\
GPT-4o-mini & 0.63$^{*}$ & {\footnotesize [0.59, 0.68]} & 0.12 & 0.00 & 0.53 & 0.12 & 65 \\
Claude Haiku & 0.73$^{*}$ & {\footnotesize [0.69, 0.78]} & 0.82 & 0.00 & 0.11 & 0.20 & 30 \\
\midrule
\multicolumn{8}{@{}l}{\textit{Open-Weight LLMs}} \\
Qwen3-8B & 0.60$^{*}$ & {\footnotesize [0.56, 0.64]} & 1.00 & 0.00 & 0.02 & 0.16 & 30 \\
Qwen3-32B & 0.68$^{*}$ & {\footnotesize [0.63, 0.72]} & 0.99 & 0.00 & 0.03 & 0.20 & 40 \\
Gemma-3-27B & 0.64$^{*}$ & {\footnotesize [0.60, 0.69]} & 0.05 & 0.00 & 0.60 & 0.10 & 105 \\
GPT-oss-20B & 0.62$^{*}$ & {\footnotesize [0.57, 0.66]} & 0.22 & 0.00 & 0.51 & 0.22 & 25 \\
Llama-3.3-70B & 0.68$^{*}$ & {\footnotesize [0.63, 0.72]} & 0.99 & 0.00 & 0.03 & 0.06 & 135 \\
Mistral-7B & 0.49\phantom{$^{*}$} & {\footnotesize [0.44, 0.54]} & 0.49 & 0.00 & 0.58 & 0.02 & 400 \\
\midrule
\multicolumn{8}{@{}l}{\textit{Legal LLMs}} \\
GLM Legal & 0.77$^{*}$ & {\footnotesize [0.72, 0.80]} & 0.59 & 0.00 & 0.22 & 0.20 & 33 \\
SaulLM-7B & 0.52\phantom{$^{*}$} & {\footnotesize [0.50, 0.53]} & 1.00 & 0.93 & 0.02 & 0.78 & 0 \\
\midrule
\multicolumn{8}{@{}l}{\textit{Supervised ML}} \\
Linear QR & 0.79$^{*}$ & {\footnotesize [0.75, 0.83]} & 0.65 & 0.02 & 0.08 & 0.09 & 86 \\
LightGBM & 0.80$^{*}$ & {\footnotesize [0.76, 0.84]} & 0.00 & 0.00 & 0.22 & 0.14 & 55 \\
CatBoost & 0.80$^{*}$ & {\footnotesize [0.77, 0.84]} & 0.00 & 0.00 & 0.20 & 0.11 & 64 \\
Hurdle & 0.79$^{*}$ & {\footnotesize [0.75, 0.83]} & 0.84 & 0.05 & 0.08 & 0.13 & 63 \\
TF-IDF text & 0.81$^{*}$ & {\footnotesize [0.77, 0.85]} & 0.00 & 0.00 & 0.23 & 0.15 & 48 \\
\midrule
\multicolumn{8}{@{}l}{\textit{Retrieval Baselines}} \\
kNN ($k{=}20$) & 0.74$^{*}$ & {\footnotesize [0.70, 0.78]} & 0.79 & 0.03 & 0.07 & 0.14 & 59 \\
\midrule
\multicolumn{8}{@{}l}{\textit{Simple Baselines}} \\
Hier.\ prior & 0.57$^{*}$ & {\footnotesize [0.51, 0.62]} & 0.65 & 0.00 & 0.07 & 0.12 & 107 \\
Progress & 0.70$^{*}$ & {\footnotesize [0.66, 0.74]} & 0.94 & 0.00 & 0.02 & 0.10 & 76 \\
Timing-only & \multicolumn{2}{c}{--} & -- & -- & -- & -- & -- \\
Comp.-only & \multicolumn{2}{c}{--} & -- & -- & -- & -- & -- \\
\bottomrule
\end{tabular}
\end{table*}

\begin{table*}[t]
\centering
\caption{Ranking, Abstention and Subgroup Robustness at State C. Excess Spearman: observed rank correlation of p50 with the outcome minus its mean under 1,000 permutations within practice group $\times$ early-activity strata (one-sided test). AURC gain: $1-\mathrm{AURC}/\bar{L}$ when abstaining first on the widest relative 80\% intervals, $(p_{90}-p_{10})/(p_{50}+1)$; positive: abstention lowers the loss, negative: the width signal is anti-informative. New/returning: mean pinball loss for matters of clients without vs.\ with history. 95\% client-cluster bootstrap intervals; $^{*}$: Holm-adjusted $p<0.05$ across the 20 baselines (two-sided for AURC gain and the ratio). SaulLM-7B's positive AURC gain is an artefact of zero-width intervals for 93\% of matters. --: no C-state forecast. Post-hoc analysis of the frozen test predictions.}
\label{tab:robustness}
\vspace{4pt}
\small
\setlength{\tabcolsep}{4pt}
\renewcommand{\arraystretch}{1.03}
\begin{tabular}{@{}lrr@{\hspace{3pt}}lr@{\hspace{3pt}}l@{}}
\toprule
\textbf{Model} & \textbf{Excess} & \multicolumn{2}{c}{\textbf{AURC gain}} & \multicolumn{2}{c}{\textbf{New / returning loss}} \\
 & \textbf{Spearman} & & {\footnotesize 95\% CI} & & {\footnotesize 95\% CI} \\
\midrule
\multicolumn{6}{@{}l}{\textit{Commercial LLMs}} \\
GPT-5.5 & +0.37$^{*}$ & +0.31$^{*}$ & {\footnotesize [0.13, 0.46]} & 1.23\phantom{$^{*}$} & {\footnotesize [0.62, 2.32]} \\
Gemini 3.1 FL & +0.29$^{*}$ & $-$0.10\phantom{$^{*}$} & {\footnotesize [$-$0.33, 0.09]} & 1.33\phantom{$^{*}$} & {\footnotesize [0.74, 2.31]} \\
GPT-4o-mini & +0.10$^{*}$ & $-$0.20\phantom{$^{*}$} & {\footnotesize [$-$0.48, 0.06]} & 1.23\phantom{$^{*}$} & {\footnotesize [0.73, 2.06]} \\
Claude Haiku & +0.26$^{*}$ & $-$0.14\phantom{$^{*}$} & {\footnotesize [$-$0.49, 0.16]} & 1.25\phantom{$^{*}$} & {\footnotesize [0.64, 2.29]} \\
\midrule
\multicolumn{6}{@{}l}{\textit{Open-Weight LLMs}} \\
Qwen3-8B & +0.08$^{*}$ & $-$0.49$^{*}$ & {\footnotesize [$-$0.65, $-$0.33]} & 1.21\phantom{$^{*}$} & {\footnotesize [0.73, 1.98]} \\
Qwen3-32B & +0.18$^{*}$ & $-$0.24\phantom{$^{*}$} & {\footnotesize [$-$0.54, $-$0.00]} & 1.16\phantom{$^{*}$} & {\footnotesize [0.63, 2.05]} \\
Gemma-3-27B & +0.13$^{*}$ & $-$0.45$^{*}$ & {\footnotesize [$-$0.68, $-$0.18]} & 1.29\phantom{$^{*}$} & {\footnotesize [0.84, 2.02]} \\
GPT-oss-20B & +0.14$^{*}$ & $-$0.70$^{*}$ & {\footnotesize [$-$1.01, $-$0.44]} & 1.13\phantom{$^{*}$} & {\footnotesize [0.76, 1.71]} \\
Llama-3.3-70B & +0.18$^{*}$ & $-$0.49$^{*}$ & {\footnotesize [$-$0.78, $-$0.19]} & 1.14\phantom{$^{*}$} & {\footnotesize [0.70, 1.85]} \\
Mistral-7B & +0.02\phantom{$^{*}$} & +0.07\phantom{$^{*}$} & {\footnotesize [$-$0.01, 0.13]} & 1.18\phantom{$^{*}$} & {\footnotesize [1.00, 1.41]} \\
\midrule
\multicolumn{6}{@{}l}{\textit{Legal LLMs}} \\
GLM Legal & +0.30$^{*}$ & $-$0.28\phantom{$^{*}$} & {\footnotesize [$-$0.60, 0.03]} & 1.29\phantom{$^{*}$} & {\footnotesize [0.66, 2.39]} \\
SaulLM-7B & +0.06$^{*}$ & +0.18$^{*}$ & {\footnotesize [0.10, 0.27]} & 0.97\phantom{$^{*}$} & {\footnotesize [0.57, 1.57]} \\
\midrule
\multicolumn{6}{@{}l}{\textit{Supervised ML}} \\
Linear QR & +0.25$^{*}$ & +0.07\phantom{$^{*}$} & {\footnotesize [$-$0.16, 0.25]} & 1.14\phantom{$^{*}$} & {\footnotesize [0.61, 2.10]} \\
LightGBM & +0.26$^{*}$ & $-$0.18\phantom{$^{*}$} & {\footnotesize [$-$0.44, 0.03]} & 1.18\phantom{$^{*}$} & {\footnotesize [0.61, 2.14]} \\
CatBoost & +0.27$^{*}$ & $-$0.03\phantom{$^{*}$} & {\footnotesize [$-$0.33, 0.23]} & 1.21\phantom{$^{*}$} & {\footnotesize [0.63, 2.18]} \\
Hurdle & +0.26$^{*}$ & +0.04\phantom{$^{*}$} & {\footnotesize [$-$0.22, 0.24]} & 1.16\phantom{$^{*}$} & {\footnotesize [0.60, 2.12]} \\
TF-IDF text & +0.28$^{*}$ & $-$0.33$^{*}$ & {\footnotesize [$-$0.59, $-$0.13]} & 1.18\phantom{$^{*}$} & {\footnotesize [0.60, 2.15]} \\
\midrule
\multicolumn{6}{@{}l}{\textit{Retrieval Baselines}} \\
kNN ($k{=}20$) & +0.21$^{*}$ & +0.07\phantom{$^{*}$} & {\footnotesize [$-$0.15, 0.27]} & 1.20\phantom{$^{*}$} & {\footnotesize [0.65, 2.16]} \\
\midrule
\multicolumn{6}{@{}l}{\textit{Simple Baselines}} \\
Hier.\ prior & +0.03$^{*}$ & +0.14\phantom{$^{*}$} & {\footnotesize [$-$0.08, 0.32]} & 1.18\phantom{$^{*}$} & {\footnotesize [0.66, 2.08]} \\
Progress & +0.13$^{*}$ & $-$0.30\phantom{$^{*}$} & {\footnotesize [$-$0.57, $-$0.06]} & 1.16\phantom{$^{*}$} & {\footnotesize [0.62, 2.10]} \\
Timing-only & -- & \multicolumn{2}{c}{--} & \multicolumn{2}{c}{--} \\
Comp.-only & -- & \multicolumn{2}{c}{--} & \multicolumn{2}{c}{--} \\
\bottomrule
\end{tabular}
\end{table*}

\begin{table*}[t]
\centering
\caption{Alternative Abstention Signals and Distribution Shift at State C. Left: AURC gain $1-\mathrm{AURC}/\bar{L}$ for the absolute log error $|\log((p_{50}+1)/(y+1))|$ when abstaining first on the largest value of each signal: relative width $(p_{90}-p_{10})/(p_{50}+1)$, absolute width $p_{90}-p_{10}$, forecast size $p_{50}$, cross-LLM disagreement (SD of $\log(1+p_{50})$ over the 12 LLMs) and recorded early hours. Gains from size signals partly reflect abstaining on larger matters. Right: ratio of mean absolute log error in a shifted vs.\ the remaining subgroup: practice groups smaller than the median fit-split group ($n=129$), descriptions in the top tercile of rare-token share ($n=333$; fit-split document frequency $<5$), and horizon start after the subset median ($n=500$). $^{*}$: Holm-adjusted $p<0.05$ across the 20 baselines (client-cluster bootstrap). --: no C-state forecast. Post-hoc analysis of the frozen test predictions.}
\label{tab:abstention-shift}
\vspace{4pt}
\small
\setlength{\tabcolsep}{4pt}
\renewcommand{\arraystretch}{1.03}
\begin{tabular}{@{}lrrrrrrrr@{}}
\toprule
\textbf{Model} & \multicolumn{5}{c}{\textbf{AURC gain by abstention signal}} & \multicolumn{3}{c}{\textbf{Shift ratio}} \\
\cmidrule(lr){2-6}\cmidrule(l){7-9}
 & \textbf{Rel.\,w.} & \textbf{Abs.\,w.} & \textbf{$p_{50}$} & \textbf{Disagr.} & \textbf{Early h} & \textbf{Rare PG} & \textbf{Rare voc.} & \textbf{Late} \\
\midrule
\multicolumn{9}{@{}l}{\textit{Commercial LLMs}} \\
GPT-5.5 & +0.23$^{*}$ & +0.20$^{*}$ & +0.09$^{*}$ & +0.02\phantom{$^{*}$} & +0.11$^{*}$ & 0.89\phantom{$^{*}$} & 1.14\phantom{$^{*}$} & 0.91\phantom{$^{*}$} \\
Gemini 3.1 FL & +0.12$^{*}$ & +0.22$^{*}$ & +0.20$^{*}$ & +0.13$^{*}$ & +0.01\phantom{$^{*}$} & 1.08\phantom{$^{*}$} & 1.14\phantom{$^{*}$} & 0.93\phantom{$^{*}$} \\
GPT-4o-mini & +0.08$^{*}$ & +0.07$^{*}$ & +0.06$^{*}$ & +0.18$^{*}$ & +0.01\phantom{$^{*}$} & 1.16\phantom{$^{*}$} & 1.07\phantom{$^{*}$} & 0.99\phantom{$^{*}$} \\
Claude Haiku & +0.11$^{*}$ & +0.15$^{*}$ & +0.12$^{*}$ & +0.11$^{*}$ & +0.08$^{*}$ & 0.97\phantom{$^{*}$} & 1.14\phantom{$^{*}$} & 0.97\phantom{$^{*}$} \\
\midrule
\multicolumn{9}{@{}l}{\textit{Open-Weight LLMs}} \\
Qwen3-8B & $-$0.05\phantom{$^{*}$} & +0.12$^{*}$ & +0.11$^{*}$ & +0.20$^{*}$ & +0.05$^{*}$ & 1.13\phantom{$^{*}$} & 1.09\phantom{$^{*}$} & 0.97\phantom{$^{*}$} \\
Qwen3-32B & +0.05\phantom{$^{*}$} & +0.11$^{*}$ & +0.09$^{*}$ & +0.17$^{*}$ & +0.03\phantom{$^{*}$} & 1.14\phantom{$^{*}$} & 1.10\phantom{$^{*}$} & 0.96\phantom{$^{*}$} \\
Gemma-3-27B & +0.03\phantom{$^{*}$} & +0.12$^{*}$ & +0.11$^{*}$ & +0.23$^{*}$ & $-$0.02\phantom{$^{*}$} & 1.27$^{*}$ & 1.07\phantom{$^{*}$} & 1.03\phantom{$^{*}$} \\
GPT-oss-20B & $-$0.12$^{*}$ & +0.18$^{*}$ & +0.17$^{*}$ & +0.19$^{*}$ & +0.05\phantom{$^{*}$} & 1.17\phantom{$^{*}$} & 1.13\phantom{$^{*}$} & 1.05\phantom{$^{*}$} \\
Llama-3.3-70B & +0.07\phantom{$^{*}$} & +0.16$^{*}$ & +0.14$^{*}$ & +0.21$^{*}$ & +0.05\phantom{$^{*}$} & 1.12\phantom{$^{*}$} & 1.11\phantom{$^{*}$} & 1.02\phantom{$^{*}$} \\
Mistral-7B & +0.16$^{*}$ & +0.11$^{*}$ & +0.09$^{*}$ & +0.18$^{*}$ & $-$0.15$^{*}$ & 1.20$^{*}$ & 1.03\phantom{$^{*}$} & 1.02\phantom{$^{*}$} \\
\midrule
\multicolumn{9}{@{}l}{\textit{Legal LLMs}} \\
GLM Legal & +0.09$^{*}$ & +0.16$^{*}$ & +0.13$^{*}$ & +0.10$^{*}$ & +0.05\phantom{$^{*}$} & 0.99\phantom{$^{*}$} & 1.11\phantom{$^{*}$} & 0.98\phantom{$^{*}$} \\
SaulLM-7B & +0.00\phantom{$^{*}$} & +0.00\phantom{$^{*}$} & +0.00\phantom{$^{*}$} & +0.03\phantom{$^{*}$} & +0.22$^{*}$ & 0.78\phantom{$^{*}$} & 1.01\phantom{$^{*}$} & 0.95\phantom{$^{*}$} \\
\midrule
\multicolumn{9}{@{}l}{\textit{Supervised ML}} \\
Linear QR & +0.10$^{*}$ & +0.15$^{*}$ & +0.13$^{*}$ & +0.06\phantom{$^{*}$} & +0.09$^{*}$ & 0.92\phantom{$^{*}$} & 1.12\phantom{$^{*}$} & 0.95\phantom{$^{*}$} \\
LightGBM & +0.07\phantom{$^{*}$} & +0.20$^{*}$ & +0.14$^{*}$ & +0.08$^{*}$ & +0.12$^{*}$ & 0.97\phantom{$^{*}$} & 1.16\phantom{$^{*}$} & 0.95\phantom{$^{*}$} \\
CatBoost & +0.12$^{*}$ & +0.18$^{*}$ & +0.12$^{*}$ & +0.05\phantom{$^{*}$} & +0.10$^{*}$ & 0.93\phantom{$^{*}$} & 1.14\phantom{$^{*}$} & 0.96\phantom{$^{*}$} \\
Hurdle & +0.07\phantom{$^{*}$} & +0.17$^{*}$ & +0.10$^{*}$ & +0.09$^{*}$ & +0.11$^{*}$ & 1.01\phantom{$^{*}$} & 1.14\phantom{$^{*}$} & 0.94\phantom{$^{*}$} \\
TF-IDF text & +0.03\phantom{$^{*}$} & +0.20$^{*}$ & +0.16$^{*}$ & +0.07\phantom{$^{*}$} & +0.09$^{*}$ & 0.93\phantom{$^{*}$} & 1.15\phantom{$^{*}$} & 0.96\phantom{$^{*}$} \\
\midrule
\multicolumn{9}{@{}l}{\textit{Retrieval Baselines}} \\
kNN ($k{=}20$) & +0.05\phantom{$^{*}$} & +0.12$^{*}$ & +0.08\phantom{$^{*}$} & +0.06\phantom{$^{*}$} & +0.13$^{*}$ & 1.00\phantom{$^{*}$} & 1.12\phantom{$^{*}$} & 0.92\phantom{$^{*}$} \\
\midrule
\multicolumn{9}{@{}l}{\textit{Simple Baselines}} \\
Hier.\ prior & +0.09$^{*}$ & +0.15$^{*}$ & +0.11$^{*}$ & +0.08$^{*}$ & +0.14$^{*}$ & 1.01\phantom{$^{*}$} & 1.14\phantom{$^{*}$} & 0.99\phantom{$^{*}$} \\
Progress & $-$0.01\phantom{$^{*}$} & +0.08$^{*}$ & +0.08$^{*}$ & +0.08$^{*}$ & +0.11$^{*}$ & 1.01\phantom{$^{*}$} & 1.12\phantom{$^{*}$} & 0.96\phantom{$^{*}$} \\
Timing-only & -- & -- & -- & -- & -- & -- & -- & -- \\
Comp.-only & -- & -- & -- & -- & -- & -- & -- & -- \\
\bottomrule
\end{tabular}
\end{table*}

\section{Illustrative examples}
\label{app:illustrative examples}
\begin{figure*}[t]
    \centering
    \includegraphics[width=\textwidth]{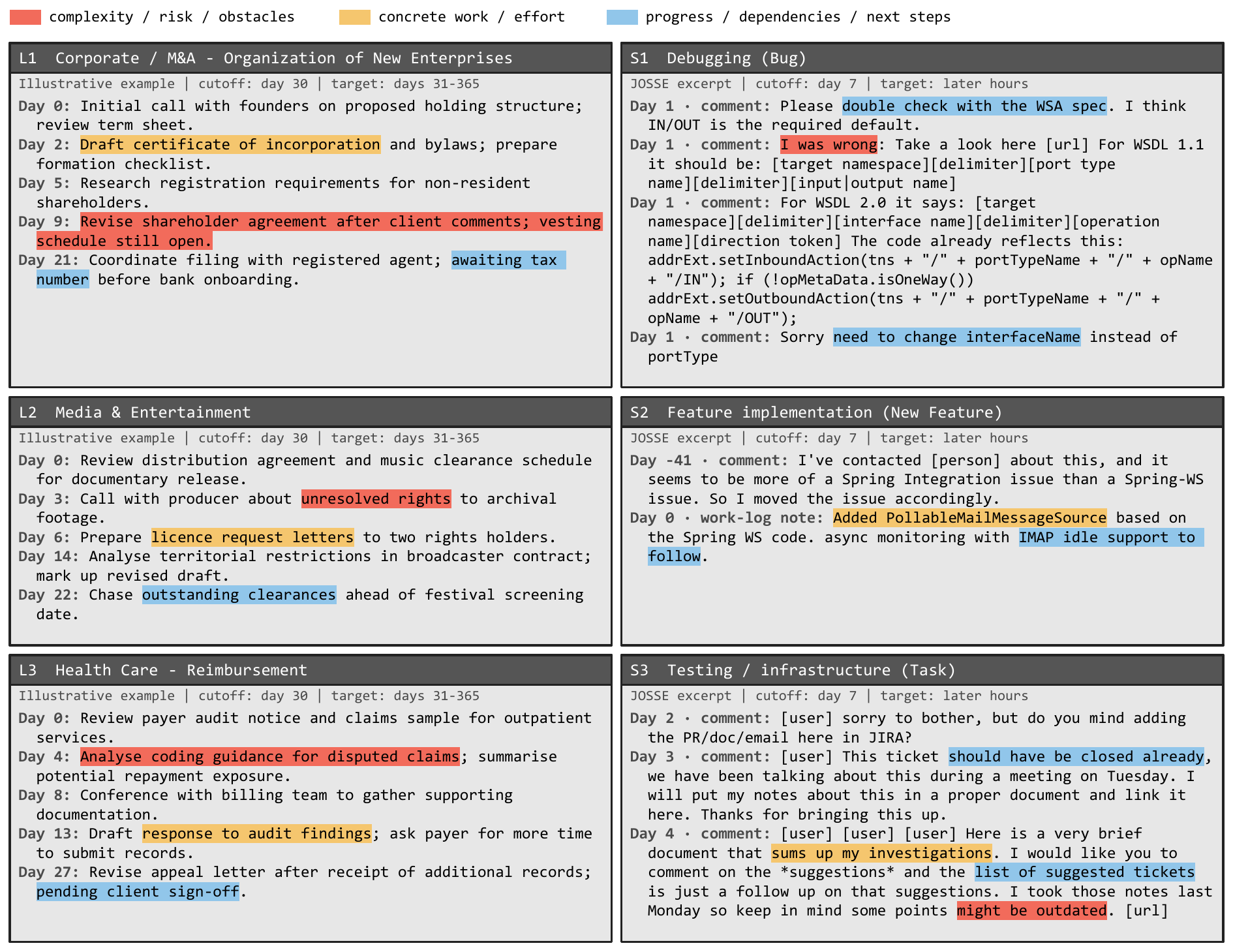}
    \caption{Illustrative examples of professional task narratives across legal and software domains.
    The left column presents three synthetic legal narratives illustrating distinct practice areas: Corporate/M\&A, Media \& Entertainment, and Health Care. The right column presents authentic, de-identified excerpts from software engineering issues in JOSSE, covering debugging, feature implementation, and testing/infrastructure. All narratives represent information available at the prediction cutoff (day 30 for Legal and day 7 for Software). Highlighted phrases illustrate three categories of potentially effort-relevant information: red: challenges and uncertainty, orange: work activities, and blue: progress and remaining work. Highlights are qualitative annotations rather than model-derived feature importance. Legal examples are synthetic illustrations, not actual benchmark observations.}
    \label{fig:narrative_examples}
\end{figure*}

Figure~\ref{fig:narrative_examples} illustrates the types of
task-specific textual evidence available in EFFORT-Bench.
The examples span three legal practice areas and three
software engineering task categories, highlighting
information about work activities, task challenges,
and progress toward completion. These examples
illustrate the diversity of professional narratives
used to construct the forecasting inputs.
Legal narratives are synthetic illustrations, whereas
Software excerpts are drawn from the JOSSE dataset.

\section{Additional Cross-Domain Results}
\label{app:cross_domain}
\begin{figure*}[t]
    \centering
    \includegraphics[width=\textwidth]
    {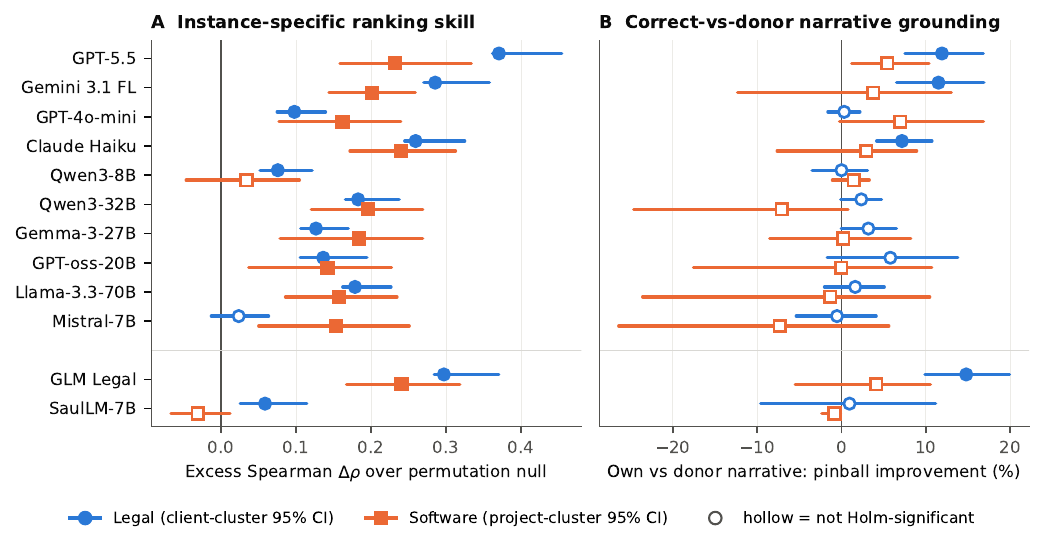}
    \caption{Cross-domain capability transfer.
    Panel A compares instance-specific ranking skill
    across Legal and Software, while Panel B compares
    own-versus-donor narrative-grounding benefits.
    Whiskers denote 95\% cluster-bootstrap confidence
    intervals. Hollow markers indicate effects
    that are not Holm-significant.}
    \label{fig:cross_domain_transfer}
\end{figure*}

This section provides supplementary evidence for the
cross-domain evaluation in Section~\ref{sec:cross_domain}.
Table~\ref{tab:cross_domain_ci} reports the complete
model-level results with 95\% confidence intervals and
statistical significance tests, complementing the
point estimates in the main text.
Figure~\ref{fig:cross_domain_transfer} visualizes
instance-specific ranking skill and narrative grounding
across the Legal and Software domains, highlighting
cross-domain variation in forecasting capabilities. 
Table~\ref{tab:perturbation_results} further reports
the full model-level results of the controlled evidence
perturbation experiments across both domains, including
95\% confidence intervals. These results complement
the main evaluation by examining forecasting robustness
to donor substitution, word-order disruption, and
content-word masking.

\begin{figure*}[t]
    \centering
    \includegraphics[width=\textwidth]
    {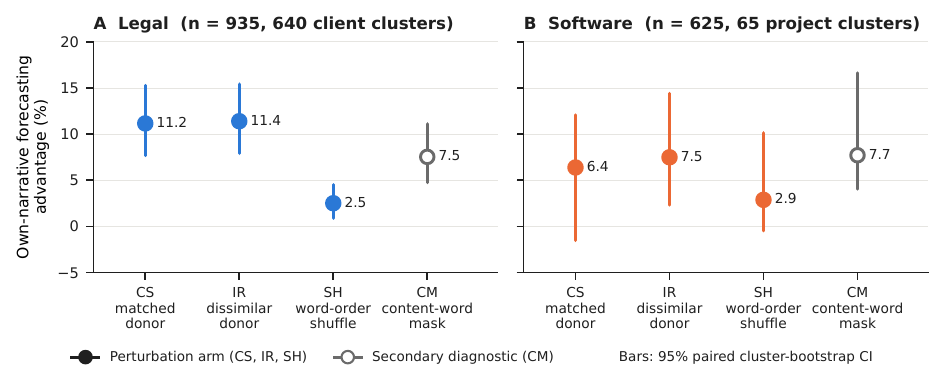}
    \caption{\textbf{Forecasting robustness to controlled
    narrative perturbations.}
    Four-model pooled forecasting advantage of the
    correct task narrative relative to matched-donor
    (CS), dissimilar-donor (IR), word-order-shuffled
    (SH), and content-word-masked (CM) narratives
    across the Legal and Software domains.
    Points represent relative reductions in mean
    pinball loss, with 95\% paired cluster-bootstrap
    confidence intervals. Positive values indicate
    better forecasting performance with the correct
    narrative. Full statistical tests are reported
    in Table~\ref{tab:perturbation_results}.}
    \label{fig:evidence_perturbation}
\end{figure*}

\begin{figure*}[t]
    \centering
    \includegraphics[width=\textwidth]
    {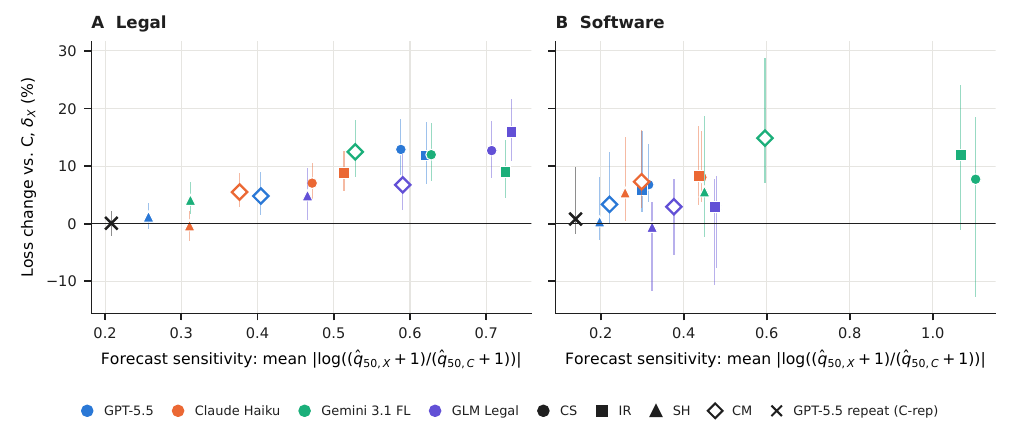}
    \caption{\textbf{Forecast sensitivity and predictive
    degradation under narrative perturbations.}
    Each point represents a model--perturbation
    combination in the Legal or Software domain.
    The horizontal axis measures the mean absolute
    log change in predicted median future hours
    relative to the correct-narrative condition (C).
    The vertical axis reports the corresponding
    relative change in mean pinball loss.
    Error bars indicate 95\% paired cluster-bootstrap
    confidence intervals for the loss effect.
    The repeated-prompt control (C-rep) provides
    a reference for GPT-5.5 prediction variability.
    This analysis is exploratory.}
    \label{fig:evidence_sensitivity}
\end{figure*}

\begin{figure*}[t]
    \centering
    \includegraphics[width=\textwidth]
    {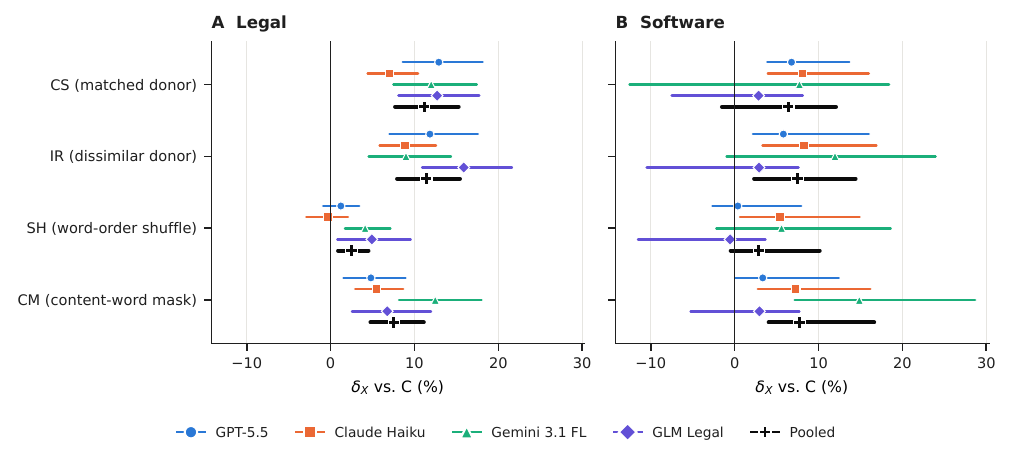}
    \caption{\textbf{Model-level heterogeneity in
    evidence-perturbation effects.}
    Relative forecasting advantage of the correct
    task narrative over matched-donor (CS),
    dissimilar-donor (IR), word-order-shuffled (SH),
    and content-word-masked (CM) alternatives.
    Results are reported separately for four LLMs
    and their pooled estimate across the Legal
    and Software domains.
    Horizontal bars represent 95\% paired
    cluster-bootstrap confidence intervals.
    Positive values indicate lower forecasting
    loss under the correct-narrative condition.}
    \label{fig:perturbation_by_model}
\end{figure*}

Figures~\ref{fig:evidence_perturbation},
\ref{fig:evidence_sensitivity}, and
\ref{fig:perturbation_by_model} provide additional
cross-domain evidence on forecasting robustness to
narrative perturbations. They summarize pooled
perturbation effects, the relationship between
forecast sensitivity and predictive degradation,
and model-level heterogeneity across the Legal
and Software domains.

\begin{table*}[t]
\centering
\caption{Cross-domain results with 95\% confidence intervals and Holm-adjusted $p$-values. Legal: Firm A T4 test subset (1{,}000 matters), client-cluster bootstrap; Software: JOSSE v2 test (780 issues, 76 projects), project-cluster bootstrap; 2{,}000 replicates. Forecast skill: percentile CI, not tested. Excess ranking skill: basic bootstrap CI; $p$ from a one-sided within-stratum permutation test (1{,}000 permutations), Holm-adjusted across baselines within each domain (Legal: 20 baselines; Software: 18 baselines in the primary run, 20 with the legal-domain LLMs). Own-vs-donor grounding: percentile CI; bootstrap $p$, Holm-adjusted within the frozen comparison family (Legal: cross-model grounding family; Software: each model's evidence-contrast family). $p_H$: Holm-adjusted $p$.}
\label{tab:cross_domain_ci}
\fontsize{8}{9.6}\selectfont
\setlength{\tabcolsep}{3.5pt}
\begin{tabular}{@{}l l rr rr rr@{}}
\toprule
 & & \multicolumn{2}{c}{\textbf{Forecast Skill (\%)}} & \multicolumn{2}{c}{\textbf{Excess Ranking Skill}} & \multicolumn{2}{c}{\textbf{Own-vs-Donor Grounding (\%)}} \\
\cmidrule(lr){3-4}\cmidrule(lr){5-6}\cmidrule(l){7-8}
\textbf{Model} & \textbf{Domain} & Estimate [95\% CI] & & Estimate [95\% CI] & $p_H$ & Estimate [95\% CI] & $p_H$ \\
\midrule
\multicolumn{8}{@{}l}{\textit{Commercial LLMs}} \\
GPT-5.5 & Legal & 20.4 [13.5, 28.3] &  & 0.37$^{\dagger}$ [0.36, 0.45] & 0.020 & 11.9$^{\dagger}$ [7.5, 16.8] & 0.004 \\
 & Software & $-$0.3 [$-$5.8, 11.6] &  & 0.23$^{\dagger}$ [0.16, 0.33] & 0.018 & 5.4 [1.2, 10.4] & 0.057 \\
Gemini 3.1 FL & Legal & 13.4 [5.8, 20.9] &  & 0.29$^{\dagger}$ [0.27, 0.36] & 0.020 & 11.5$^{\dagger}$ [6.5, 16.9] & 0.004 \\
 & Software & $-$30.6 [$-$74.6, $-$12.4] &  & 0.20$^{\dagger}$ [0.14, 0.26] & 0.018 & 3.8 [$-$12.3, 13.0] & 0.792 \\
GPT-4o-mini & Legal & $-$4.8 [$-$11.4, 0.8] &  & 0.10$^{\dagger}$ [0.07, 0.14] & 0.020 & 0.3 [$-$1.6, 2.2] & 0.749 \\
 & Software & $-$41.5 [$-$107.4, $-$19.6] &  & 0.16$^{\dagger}$ [0.08, 0.24] & 0.018 & 7.0 [$-$0.2, 16.8] & 0.128 \\
Claude Haiku & Legal & 14.3 [8.9, 20.7] &  & 0.26$^{\dagger}$ [0.24, 0.32] & 0.020 & 7.2$^{\dagger}$ [4.2, 10.7] & 0.004 \\
 & Software & $-$7.1 [$-$43.0, 7.5] &  & 0.24$^{\dagger}$ [0.17, 0.31] & 0.018 & 2.9 [$-$7.6, 8.9] & 1.000 \\
\addlinespace[2pt]
\multicolumn{8}{@{}l}{\textit{Open-Weight LLMs}} \\
Qwen3-8B & Legal & $-$10.1 [$-$18.0, $-$4.0] &  & 0.08$^{\dagger}$ [0.05, 0.12] & 0.020 & 0.0 [$-$3.5, 3.1] & 0.999 \\
 & Software & $-$22.1 [$-$28.8, $-$12.7] &  & 0.03 [$-$0.05, 0.10] & 0.150 & 1.5 [$-$1.1, 3.3] & 0.322 \\
Qwen3-32B & Legal & 1.8 [$-$2.4, 6.2] &  & 0.18$^{\dagger}$ [0.17, 0.24] & 0.020 & 2.3 [$-$0.1, 4.7] & 0.244 \\
 & Software & $-$22.7 [$-$67.8, $-$6.8] &  & 0.20$^{\dagger}$ [0.12, 0.27] & 0.018 & $-$7.1 [$-$24.7, 0.8] & 0.380 \\
Gemma-3-27B & Legal & $-$14.2 [$-$27.6, $-$3.9] &  & 0.13$^{\dagger}$ [0.11, 0.17] & 0.020 & 3.2 [0.0, 6.5] & 0.212 \\
 & Software & $-$26.0 [$-$60.9, $-$14.3] &  & 0.18$^{\dagger}$ [0.08, 0.27] & 0.018 & 0.2 [$-$8.5, 8.2] & 1.000 \\
GPT-oss-20B & Legal & $-$50.6 [$-$76.5, $-$30.7] &  & 0.14$^{\dagger}$ [0.11, 0.19] & 0.020 & 5.8 [$-$1.7, 13.8] & 0.387 \\
 & Software & $-$104.6 [$-$233.8, $-$62.2] &  & 0.14$^{\dagger}$ [0.04, 0.23] & 0.018 & 0.0 [$-$17.6, 10.7] & 0.994 \\
Llama-3.3-70B & Legal & $-$5.5 [$-$20.0, 5.5] &  & 0.18$^{\dagger}$ [0.16, 0.23] & 0.020 & 1.6 [$-$2.0, 5.1] & 0.684 \\
 & Software & $-$18.8 [$-$56.8, $-$4.9] &  & 0.16$^{\dagger}$ [0.09, 0.23] & 0.018 & $-$1.3 [$-$23.6, 10.5] & 0.885 \\
Mistral-7B & Legal & $-$292.6 [$-$402.7, $-$214.1] &  & 0.02 [$-$0.01, 0.06] & 0.126 & $-$0.5 [$-$5.4, 4.1] & 1.000 \\
 & Software & $-$85.6 [$-$213.3, $-$43.5] &  & 0.15$^{\dagger}$ [0.05, 0.25] & 0.018 & $-$7.3 [$-$26.4, 5.6] & 0.394 \\
\addlinespace[2pt]
\multicolumn{8}{@{}l}{\textit{Legal-Domain LLMs}} \\
GLM Legal & Legal & 20.3 [13.1, 28.4] &  & 0.30$^{\dagger}$ [0.28, 0.37] & 0.020 & 14.8$^{\dagger}$ [9.9, 19.9] & 0.004 \\
 & Software & $-$5.2 [$-$18.6, 5.5] &  & 0.24$^{\dagger}$ [0.17, 0.32] & 0.020 & 4.1 [$-$5.5, 10.5] & 0.852 \\
SaulLM-7B & Legal & $-$47.9 [$-$68.3, $-$31.5] &  & 0.06$^{\dagger}$ [0.03, 0.11] & 0.020 & 0.9 [$-$9.6, 11.2] & 0.906 \\
 & Software & $-$26.1 [$-$32.3, $-$15.4] &  & $-$0.03 [$-$0.07, 0.01] & 0.852 & $-$0.8 [$-$2.3, $-$0.1] & 0.060 \\
\bottomrule
\end{tabular}
\end{table*}

\begin{table*}[t]
\centering
\small
\caption{Forecasting robustness to controlled evidence perturbations: full results by domain and model.}
\label{tab:perturbation_results}
\setlength{\tabcolsep}{4pt}
\begin{tabular}{@{}ll ccccc@{}}
\toprule
& & \multicolumn{4}{c}{$\delta_X$ vs.\ C (\%)} & Primary E1 \\
\cmidrule(lr){3-6}\cmidrule(l){7-7}
Domain & Model & CS & IR & SH & CM$^{\ddagger}$ & IR $-$ CS \\
\midrule
Legal & GPT-5.5 & 12.9 [8.6, 18.1] & 11.8 [7.0, 17.6] & 1.2 [$-$0.9, 3.4] & 4.8 [1.5, 8.9] & -- \\
 & Claude Haiku & 7.0 [4.4, 10.4] & 8.9 [5.8, 12.6] & $-$0.3 [$-$2.9, 2.1] & 5.5 [2.9, 8.7] & -- \\
 & Gemini 3.1 FL & 12.0 [7.5, 17.4] & 9.0 [4.5, 14.3] & 4.1 [1.7, 7.1] & 12.5 [8.2, 18.0] & -- \\
 & GLM Legal & 12.7 [8.1, 17.7] & 15.9 [10.9, 21.6] & 4.9 [0.8, 9.6] & 6.8 [2.6, 12.0] & -- \\
\cmidrule(l){2-7}
 & \textbf{Pooled} & 11.2 [7.7, 15.3] & 11.4 [7.9, 15.4] & 2.5 [0.9, 4.5] & 7.5 [4.8, 11.1] & 0.2 [$-$2.6, 3.2] \\
\midrule
Software & GPT-5.5 & 6.8 [3.9, 13.7] & 5.8 [2.2, 16.0] & 0.4 [$-$2.6, 7.9] & 3.3 [0.1, 12.4] & -- \\
 & Claude Haiku & 8.1 [4.0, 16.0] & 8.3 [3.3, 16.9] & 5.4 [0.6, 14.9] & 7.3 [2.8, 16.2] & -- \\
 & Gemini 3.1 FL & 7.7 [$-$12.5, 18.4] & 12.0 [$-$1.0, 23.9] & 5.6 [$-$2.2, 18.6] & 14.9 [7.2, 28.7] & -- \\
 & GLM Legal & 2.8 [$-$7.5, 8.1] & 2.9 [$-$10.5, 7.6] & $-$0.5 [$-$11.5, 3.7] & 3.0 [$-$5.2, 7.7] & -- \\
\cmidrule(l){2-7}
 & \textbf{Pooled} & 6.4 [$-$1.5, 12.1] & 7.5 [2.3, 14.4] & 2.9 [$-$0.5, 10.1] & 7.7 [4.1, 16.6] & 1.1 [$-$2.2, 7.9] \\
\bottomrule
\end{tabular}

\vspace{4pt}
\begin{tabular}{@{}l l c c c c c@{}}
\toprule
Primary test (pooled) & Domain & Estimate (\%) & 95\% CI & $p$ & Holm $p$ & $n$ / clusters \\
\midrule
E1: $\delta_{\mathrm{IR}}-\delta_{\mathrm{CS}}$ & Legal & 0.2 & [$-$2.6, 3.2] & 0.81 & 1.00 & 935 / 640 \\
 & Software & 1.1 & [$-$2.2, 7.9] & 0.57 & 1.00 & 625 / 65 \\
E2: $\delta_{\mathrm{SH}}$ (C vs.\ SH) & Legal & 2.5 & [0.9, 4.5] & 0.005 & 0.020$^{\dagger}$ & 935 / 640 \\
 & Software & 2.9 & [$-$0.5, 10.1] & 0.096 & 0.29 & 625 / 65 \\
\bottomrule
\end{tabular}
\par\vspace{3pt}\begin{minipage}{0.97\textwidth}\footnotesize
\textit{Notes.} $\delta_X=(L_X-L_C)/L_X$, where $L$ is the summed per-task mean pinball loss over $\tau\in\{0.1,0.5,0.9\}$; positive values mean perturbation $X$ degrades forecasts relative to the own-narrative prompt C. Pooled: losses summed over the four models per task, on tasks valid for every model and condition. 95\% CIs: paired cluster bootstrap (2{,}000 replicates; Legal client clusters, Software project clusters). Holm adjustment over the four pre-specified primary tests only; $^{\dagger}$ Holm $p<0.05$; bootstrap $p$ resolution 0.001. Per-model entries are descriptive. E1 compares two donor-selection policies (dissimilar vs.\ matched donor) and is not a pure test of semantic relevance; SH removes within-line word order but keeps vocabulary. $^{\ddagger}$CM is a secondary diagnostic; it preserves characters but increases GPT token counts. One Claude Haiku Software response (SH arm) failed to parse after three attempts; it is not imputed and that issue is excluded from Haiku's SH contrast ($n=625$) and from all pooled Software contrasts ($n=625$).
\end{minipage}
\end{table*}

\section{Human Expert Baseline}
\label{app:human_baseline}

\paragraph{Experimental setup.}
We conduct an exploratory evaluation with three legal
experts on 60 held-out matters (53 client clusters).
Each expert predicts future recorded hours (days 31--365)
at matter opening (Stage A) and after observing day 0--30
records (Stage C), providing $p_{10}$, $p_{50}$, and
$p_{90}$ forecasts. Human ensemble predictions are
constructed using the per-quantile median across experts.
All forecasts are scored as submitted, including
non-monotonic quantile predictions.

\paragraph{Human versus AI performance.}
Table~\ref{tab:human-vs-ai} reports the full results.
At Stage A, human experts perform comparably to GPT-5.5
(pinball skill: $-6.9\%$ versus $-3.6\%$).
At Stage C, the human ensemble achieves $+45.9\%$
skill versus $+2.2\%$ for GPT-5.5.
Table~\ref{tab:human-contrasts} reports the
pre-specified statistical comparisons.

\begin{figure*}[t]
    \centering
    \includegraphics[width=\textwidth]
    {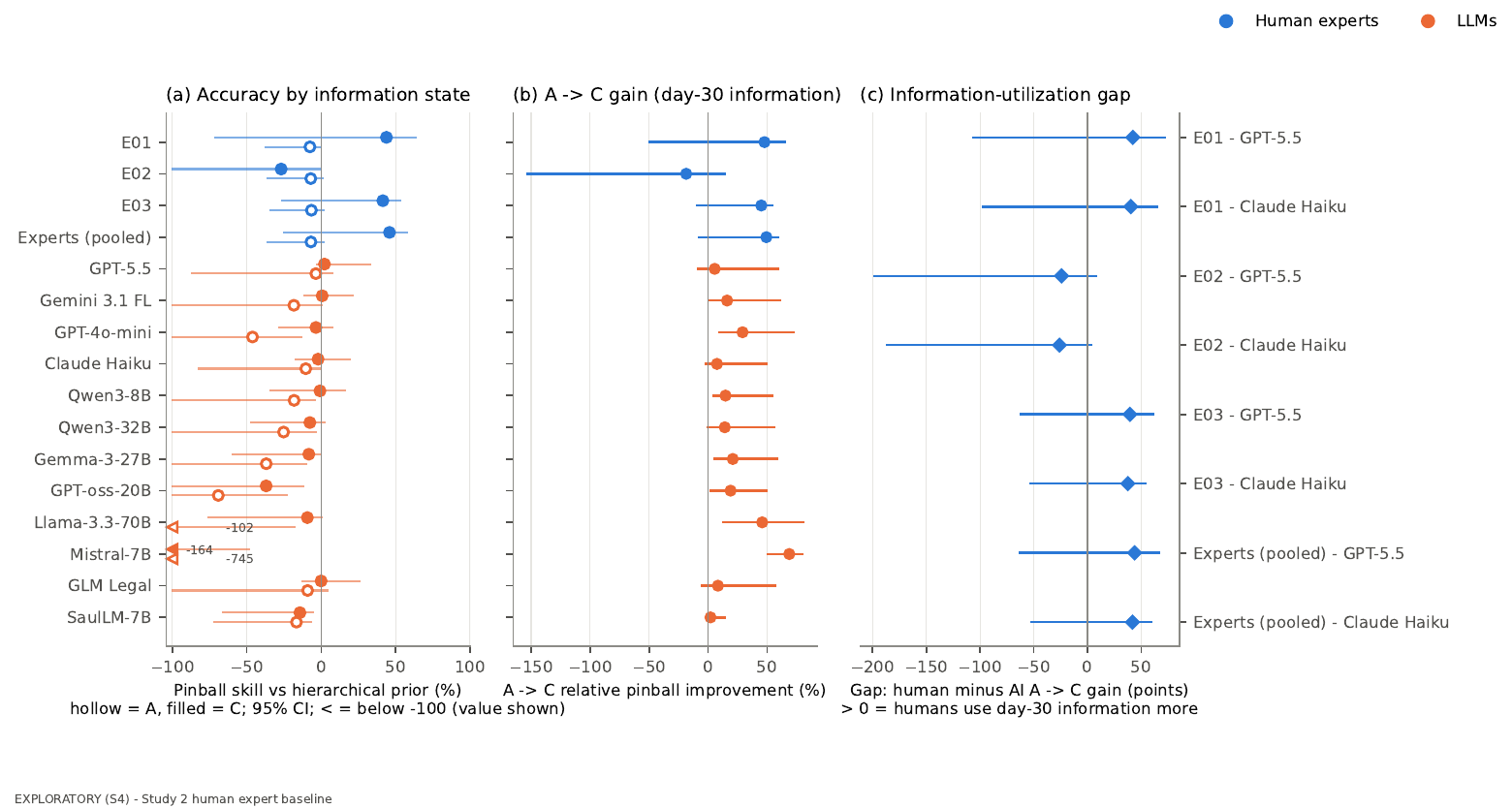}
    \caption{\textbf{Human expert forecasting
    and information utilization.}
    (a) Pinball skill relative to the hierarchical
    prior at Stage A (hollow markers) and Stage C
    (filled markers).
    (b) Relative improvement in pinball loss
    from Stage A to Stage C.
    (c) Difference between human and AI
    information gains, measured in percentage
    points.
    Error bars denote 95\% client-cluster
    bootstrap confidence intervals.
    Positive values in panel (c) indicate
    larger estimated improvements for human
    experts. Results are exploratory.}
    \label{fig:human_information_gain}
\end{figure*}

\paragraph{Information utilization and calibration.}
Figure~\ref{fig:human_information_gain} shows that
human forecasts improve by $49.3\%$ from Stage A to C,
versus $5.6\%$ for GPT-5.5.

\begin{figure*}[t]
    \centering
    \includegraphics[width=0.85\textwidth]
    {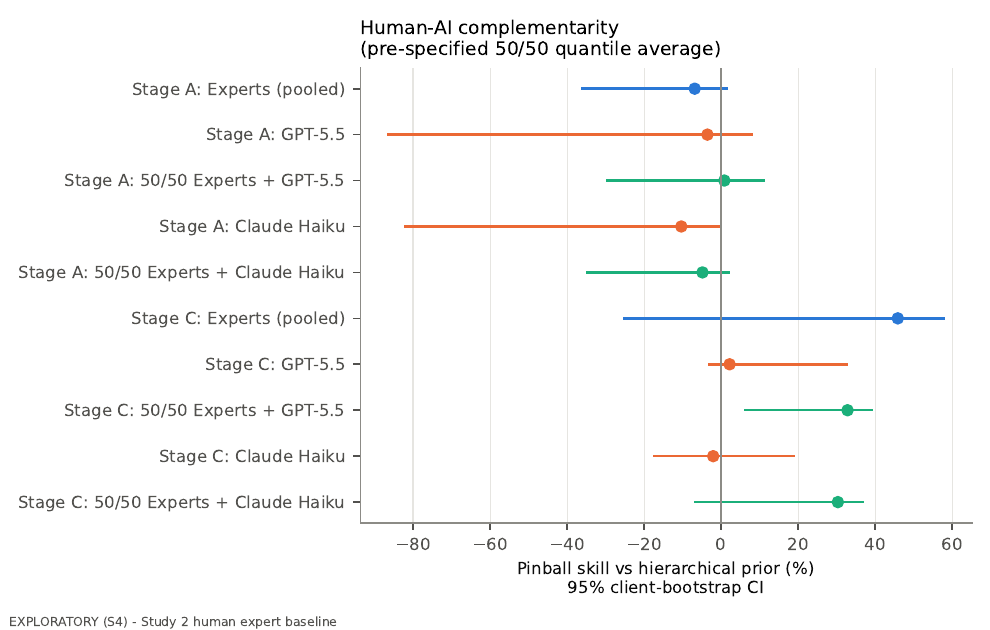}
    \caption{\textbf{Human--AI forecast combinations.}
    Pinball skill relative to the hierarchical
    prior for pooled human experts, individual
    AI models, and fixed 50/50 averages of
    human and AI quantile forecasts.
    Results are shown separately for Stage A
    and Stage C.
    Horizontal bars represent 95\%
    client-cluster bootstrap confidence intervals.
    Positive values indicate lower forecasting
    loss than the hierarchical prior.
    The combination weights are fixed rather
    than optimized on the evaluation sample.}
    \label{fig:human_ai_complementarity}
\end{figure*}

\paragraph{Human--AI combinations.}
Figure~\ref{fig:human_ai_complementarity} reports
fixed 50/50 human--AI forecast combinations.
At Stage C, the human--GPT-5.5 combination achieves
$+32.8\%$ pinball skill (95\% CI: $[6.3,39.1]$)
relative to the hierarchical prior.

\begin{table*}[t]
\centering
\small
\setlength{\tabcolsep}{4pt}
\caption{\textbf{Human experts vs.\ AI forecasting performance (Legal, Study~2).} Pinball skill is $1-\text{pinball}/\text{pinball}_{\text{hier.\ prior}}$ on the same matters (\%; higher is better). Excess Spearman is the rank correlation of p50 with the outcome minus its expectation under within-stratum permutation (instance-specific ranking). Coverage is the share of outcomes inside [p10, p90] (nominal 0.80). $n=60$ matters, 53 client clusters; 95\% client-cluster bootstrap CIs (2{,}000 replicates). Stage~A: information at opening; Stage~C: plus all day 0--30 records. Exploratory.}
\label{tab:human-vs-ai}
\resizebox{\textwidth}{!}{%
\begin{tabular}{l ccc ccc}
\toprule
 & \multicolumn{3}{c}{\textbf{Stage A} (at opening)} & \multicolumn{3}{c}{\textbf{Stage C} (+ day 0--30)} \\
\cmidrule(lr){2-4}\cmidrule(lr){5-7}
Forecaster & Pinball skill (\%) & Excess Spearman & Coverage & Pinball skill (\%) & Excess Spearman & Coverage \\
\midrule
\multicolumn{7}{l}{\textit{Human experts}} \\
\quad Expert E01 & -7.5 {\scriptsize[-37.2, -0.2]} & +0.05 {\scriptsize[-0.10, +0.18]} & 0.33 & +43.8 {\scriptsize[-71.4, +63.8]} & +0.24 {\scriptsize[+0.00, +0.35]} & 0.42 \\
\quad Expert E02 & -7.0 {\scriptsize[-36.2, +1.0]} & +0.10 {\scriptsize[+0.00, +0.17]} & 0.28 & -26.9 {\scriptsize[-211.2, -0.1]} & +0.17 {\scriptsize[-0.07, +0.32]} & 0.38 \\
\quad Expert E03 & -6.6 {\scriptsize[-34.1, +1.6]} & +0.09 {\scriptsize[-0.01, +0.18]} & 0.37 & +41.4 {\scriptsize[-26.0, +52.8]} & +0.34 {\scriptsize[+0.06, +0.47]} & 0.55 \\
\quad \textbf{Experts (pooled)} & -6.9 {\scriptsize[-36.0, +1.4]} & +0.10 {\scriptsize[-0.02, +0.18]} & 0.33 & +45.9 {\scriptsize[-25.2, +57.9]} & +0.36 {\scriptsize[+0.10, +0.44]} & 0.53 \\
\midrule
\multicolumn{7}{l}{\textit{Human + AI (50/50 quantile average)}} \\
\quad 50/50 Experts + GPT-5.5 & +0.8 {\scriptsize[-29.6, +11.2]} & +0.11 {\scriptsize[-0.04, +0.23]} & 0.57 & +32.8 {\scriptsize[+6.3, +39.1]} & +0.38 {\scriptsize[+0.11, +0.46]} & 0.58 \\
\quad 50/50 Experts + Claude Haiku & -4.9 {\scriptsize[-34.7, +2.1]} & +0.09 {\scriptsize[-0.04, +0.20]} & 0.50 & +30.3 {\scriptsize[-6.9, +36.6]} & +0.34 {\scriptsize[+0.09, +0.42]} & 0.55 \\
\midrule
\multicolumn{7}{l}{\textit{Commercial LLMs}} \\
\quad GPT-5.5 & -3.6 {\scriptsize[-86.5, +7.8]} & +0.10 {\scriptsize[-0.04, +0.21]} & 0.78 & +2.2 {\scriptsize[-3.0, +32.7]} & +0.23 {\scriptsize[-0.01, +0.36]} & 0.73 \\
\quad Gemini 3.1 FL & -18.4 {\scriptsize[-158.6, +0.0]} & +0.10 {\scriptsize[-0.01, +0.18]} & 0.38 & +0.7 {\scriptsize[-11.2, +21.3]} & +0.22 {\scriptsize[+0.02, +0.31]} & 0.50 \\
\quad GPT-4o-mini & -46.1 {\scriptsize[-315.2, -13.1]} & +0.04 {\scriptsize[-0.05, +0.12]} & 0.22 & -3.5 {\scriptsize[-28.3, +7.4]} & +0.15 {\scriptsize[+0.01, +0.22]} & 0.35 \\
\quad Claude Haiku & -10.4 {\scriptsize[-81.9, -0.5]} & +0.09 {\scriptsize[-0.05, +0.19]} & 0.73 & -2.1 {\scriptsize[-17.4, +18.9]} & +0.20 {\scriptsize[+0.01, +0.29]} & 0.63 \\
\midrule
\multicolumn{7}{l}{\textit{Open-weight LLMs}} \\
\quad Qwen3-8B & -18.2 {\scriptsize[-136.7, -4.2]} & -0.03 {\scriptsize[-0.18, +0.15]} & 0.93 & -0.8 {\scriptsize[-33.8, +16.0]} & +0.14 {\scriptsize[-0.02, +0.26]} & 0.78 \\
\quad Qwen3-32B & -25.3 {\scriptsize[-192.1, -3.7]} & +0.04 {\scriptsize[-0.05, +0.11]} & 0.77 & -7.6 {\scriptsize[-47.3, +2.1]} & +0.15 {\scriptsize[+0.02, +0.23]} & 0.70 \\
\quad Gemma-3-27B & -36.9 {\scriptsize[-242.2, -9.8]} & +0.06 {\scriptsize[-0.06, +0.14]} & 0.20 & -8.3 {\scriptsize[-59.8, -0.7]} & +0.18 {\scriptsize[+0.04, +0.26]} & 0.25 \\
\quad GPT-oss-20B & -69.1 {\scriptsize[-432.3, -22.9]} & +0.04 {\scriptsize[-0.12, +0.17]} & 0.27 & -36.9 {\scriptsize[-233.3, -11.7]} & -0.06 {\scriptsize[-0.20, +0.12]} & 0.33 \\
\quad Llama-3.3-70B & -101.7 {\scriptsize[-683.4, -17.6]} & +0.05 {\scriptsize[-0.04, +0.12]} & 0.72 & -9.3 {\scriptsize[-75.5, +0.0]} & +0.19 {\scriptsize[+0.01, +0.28]} & 0.92 \\
\quad Mistral-7B & -744.7 {\scriptsize[-4444.8, -212.5]} & +0.02 {\scriptsize[-0.07, +0.10]} & 0.53 & -163.8 {\scriptsize[-1001.9, -48.6]} & -0.06 {\scriptsize[-0.22, +0.09]} & 0.45 \\
\midrule
\multicolumn{7}{l}{\textit{Legal LLMs}} \\
\quad GLM Legal & -9.1 {\scriptsize[-109.9, +4.2]} & +0.12 {\scriptsize[-0.03, +0.24]} & 0.53 & -0.1 {\scriptsize[-12.5, +25.9]} & +0.22 {\scriptsize[+0.01, +0.33]} & 0.57 \\
\quad SaulLM-7B & -16.6 {\scriptsize[-71.9, -6.7]} & -- & 0.12 & -14.3 {\scriptsize[-66.1, -5.7]} & +0.17 {\scriptsize[+0.00, +0.31]} & 0.12 \\
\midrule
\multicolumn{7}{l}{\textit{Supervised ML}} \\
\quad Linear QR & -0.0 {\scriptsize[-8.6, +5.4]} & +0.13 {\scriptsize[+0.01, +0.19]} & 0.85 & +0.9 {\scriptsize[-4.4, +23.1]} & +0.19 {\scriptsize[+0.01, +0.29]} & 0.80 \\
\quad LightGBM & -1.3 {\scriptsize[-15.9, +8.0]} & +0.10 {\scriptsize[-0.02, +0.17]} & 0.65 & -0.2 {\scriptsize[-7.9, +21.3]} & +0.16 {\scriptsize[-0.00, +0.26]} & 0.63 \\
\quad CatBoost & +1.5 {\scriptsize[-4.4, +16.5]} & +0.06 {\scriptsize[-0.08, +0.16]} & 0.77 & +1.1 {\scriptsize[-3.8, +24.6]} & +0.15 {\scriptsize[-0.03, +0.27]} & 0.67 \\
\quad Hurdle & -- & -- & -- & +0.1 {\scriptsize[-9.0, +23.1]} & +0.12 {\scriptsize[-0.04, +0.25]} & 0.77 \\
\quad TF-IDF text & -1.1 {\scriptsize[-12.9, +8.5]} & +0.04 {\scriptsize[-0.07, +0.14]} & 0.62 & -0.1 {\scriptsize[-8.9, +22.3]} & +0.15 {\scriptsize[-0.02, +0.27]} & 0.63 \\
\midrule
\multicolumn{7}{l}{\textit{Retrieval}} \\
\quad kNN ($k{=}20$) & +0.1 {\scriptsize[-11.6, +15.5]} & +0.13 {\scriptsize[-0.07, +0.27]} & 0.83 & -2.7 {\scriptsize[-19.9, +16.1]} & +0.12 {\scriptsize[-0.05, +0.22]} & 0.73 \\
\midrule
\multicolumn{7}{l}{\textit{Simple baselines}} \\
\quad Hier.\ prior & +0.0 {\scriptsize[+0.0, +0.0]} & +0.05 {\scriptsize[-0.01, +0.12]} & 0.78 & +0.0 {\scriptsize[+0.0, +0.0]} & +0.05 {\scriptsize[-0.01, +0.12]} & 0.78 \\
\quad Progress & -- & -- & -- & -0.2 {\scriptsize[-8.1, +20.5]} & +0.13 {\scriptsize[+0.01, +0.21]} & 0.88 \\
\bottomrule
\end{tabular}}
\vspace{2pt}
\parbox{\textwidth}{\scriptsize Experts (pooled): per matter, the median of the three experts' p10, p50 and p90. Expert answers are used exactly as submitted (Progress sheet), including quantile triples that are not in increasing order. Baselines without a Stage~A state are shown as --.}
\end{table*}

\begin{table}[t]
\centering
\small
\setlength{\tabcolsep}{4pt}
\caption{\textbf{Paired contrasts.} Top: pre-specified primary
family, Stage-C pinball skill of the pooled experts minus the
comparator (percentage points; Holm-adjusted over the three
tests). Bottom: A$\to$C relative pinball improvement and the
information-utilization gap (human minus AI improvement, points;
descriptive). 95\% client-cluster bootstrap CIs.}
\label{tab:human-contrasts}
\resizebox{\columnwidth}{!}{%
\begin{tabular}{l c c c}
\toprule
\multicolumn{4}{l}{\textit{Primary family (Stage C): Experts
(pooled) minus \ldots}} \\
Comparator & Difference (pts) [95\% CI] & $p_{\text{boot}}$ &
$p_{\text{Holm}}$ \\
\midrule
GPT-5.5 & +43.7 {\scriptsize[-47.1, +59.0]} & 0.572 & 1.000 \\
CatBoost & +44.7 {\scriptsize[-45.5, +59.6]} & 0.515 & 1.000 \\
Hier.\ prior & +45.9 {\scriptsize[-25.2, +57.9]} & 0.366 & 1.000 \\
\midrule
\multicolumn{4}{l}{\textit{A$\to$C relative pinball improvement
(\%)}} \\
E01 & +47.8 {\scriptsize[-49.5, +65.3]} & & \\
E02 & -18.6 {\scriptsize[-153.4, +13.8]} & & \\
E03 & +45.0 {\scriptsize[-9.5, +54.3]} & & \\
Experts (pooled) & +49.3 {\scriptsize[-7.8, +59.4]} & & \\
GPT-5.5 & +5.6 {\scriptsize[-8.7, +59.3]} & & \\
Claude Haiku & +7.5 {\scriptsize[-2.1, +49.4]} & & \\
\midrule
\multicolumn{4}{l}{\textit{Information-utilization gap: human
minus AI A$\to$C gain (pts)}} \\
E01 $-$ GPT-5.5 & +42.2 {\scriptsize[-106.5, +71.9]} & 0.676 & \\
E01 $-$ Claude Haiku & +40.3 {\scriptsize[-96.8, +64.5]} & 0.667 & \\
E02 $-$ GPT-5.5 & -24.1 {\scriptsize[-197.8, +7.4]} & 0.229 & \\
E02 $-$ Claude Haiku & -26.1 {\scriptsize[-186.9, +3.3]} & 0.107 & \\
E03 $-$ GPT-5.5 & +39.5 {\scriptsize[-61.6, +61.4]} & 0.610 & \\
E03 $-$ Claude Haiku & +37.5 {\scriptsize[-52.8, +53.6]} & 0.526 & \\
Experts (pooled) $-$ GPT-5.5 & +43.8 {\scriptsize[-63.1, +66.3]} &
0.610 & \\
Experts (pooled) $-$ Claude Haiku & +41.8 {\scriptsize[-52.5,
+58.9]} & 0.506 & \\
\bottomrule
\end{tabular}}
\end{table}

\section{Templates and Evidence Interventions}
\label{app:prompt_templates}

\begin{figure*}[t]
    \centering
    \includegraphics[width=\textwidth]{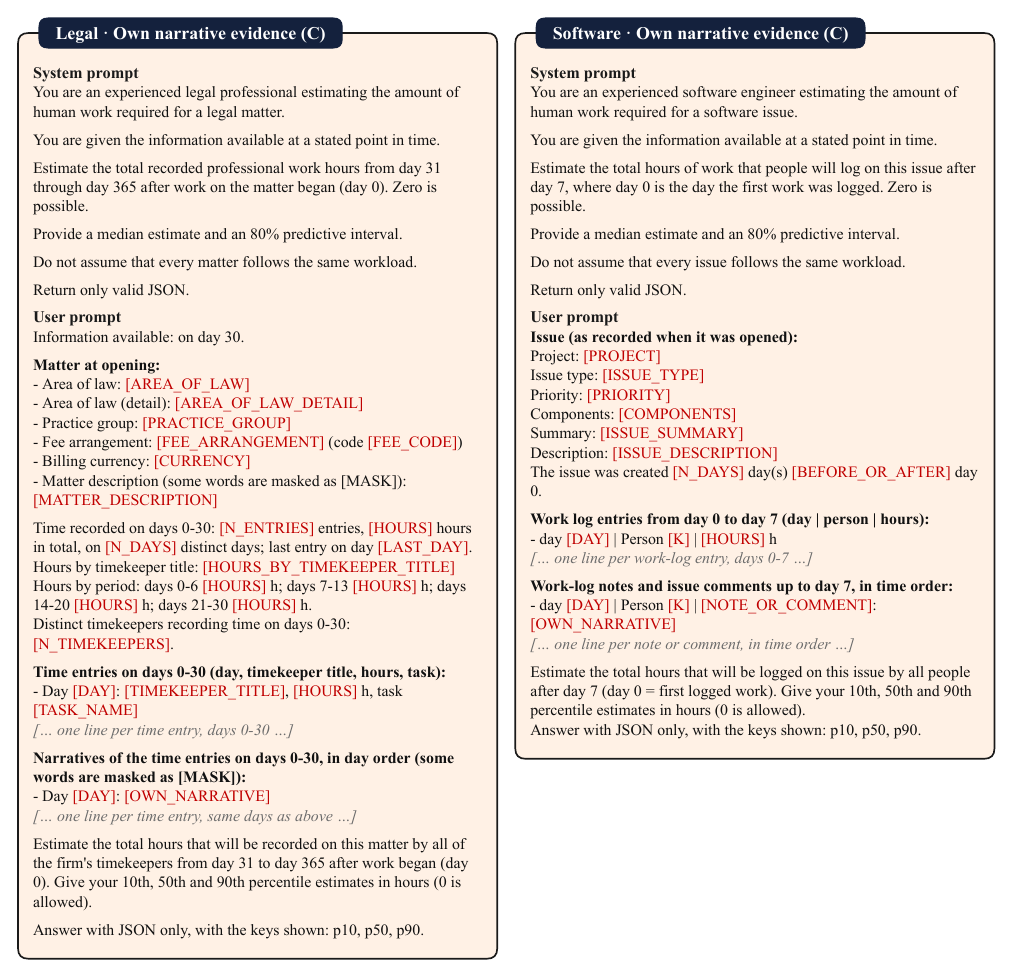}
    \caption{\textbf{Narrative-enriched forecasting prompts
    across professional domains.}
    Frozen prompt templates for the Legal and Software
    benchmarks under information state C. Variable input
    fields are represented by placeholders.}
    \label{fig:prompt_C}
\end{figure*}

This section illustrates the prompt templates used in
EFFORT-Bench to elicit probabilistic forecasts of future
recorded human effort. Figure~\ref{fig:prompt_C} presents
the narrative-enriched prompts for the Legal and Software
domains, highlighting differences in task descriptions,
information availability, and prediction horizons.

\begin{figure*}[t]
    \centering
    \includegraphics[width=\textwidth]{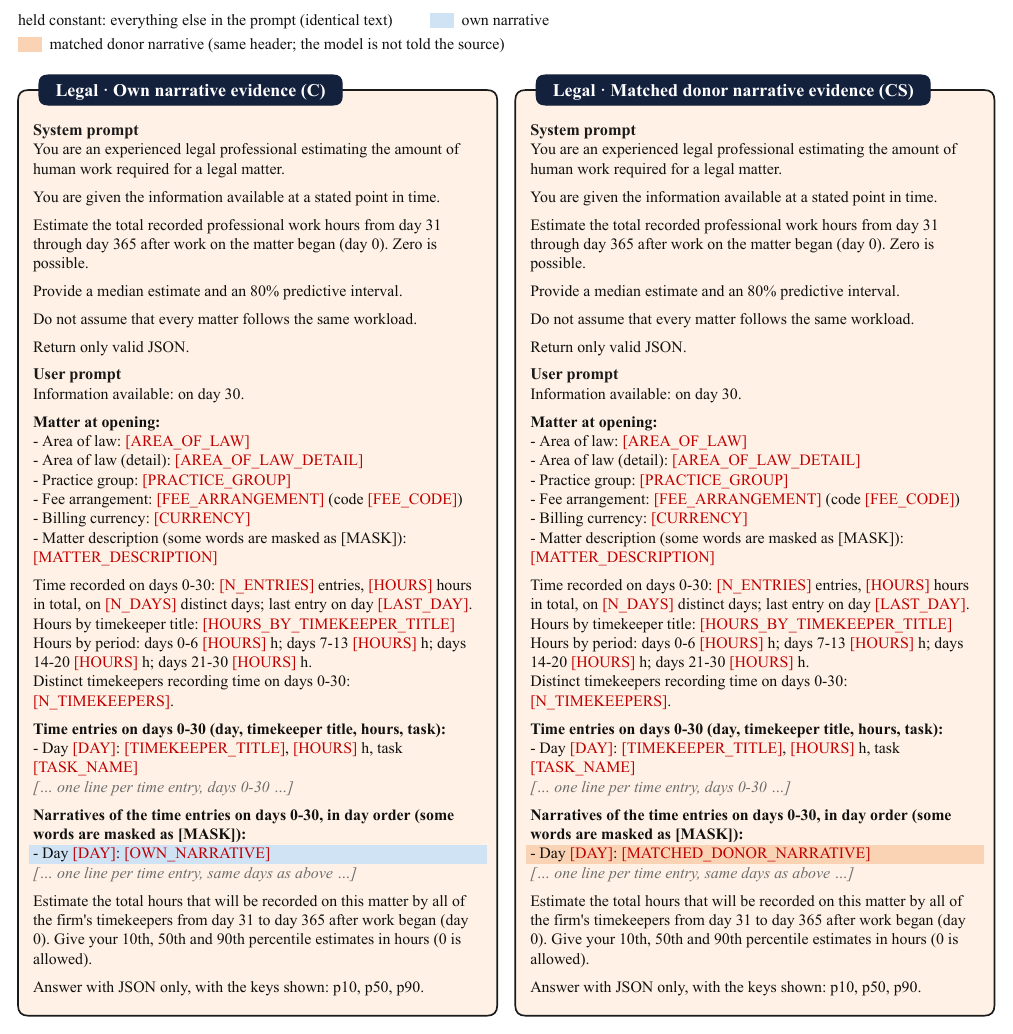}
    \caption{\textbf{Own-versus-donor narrative intervention
    in the Legal benchmark.}
    Comparison of information states C and CS, showing
    the replacement of the target matter's narrative
    with a matched donor narrative while preserving
    the remaining prompt structure.}
    \label{fig:prompt_C_vs_CS_legal}
\end{figure*}

\begin{figure*}[t]
    \centering
    \includegraphics[width=\textwidth]{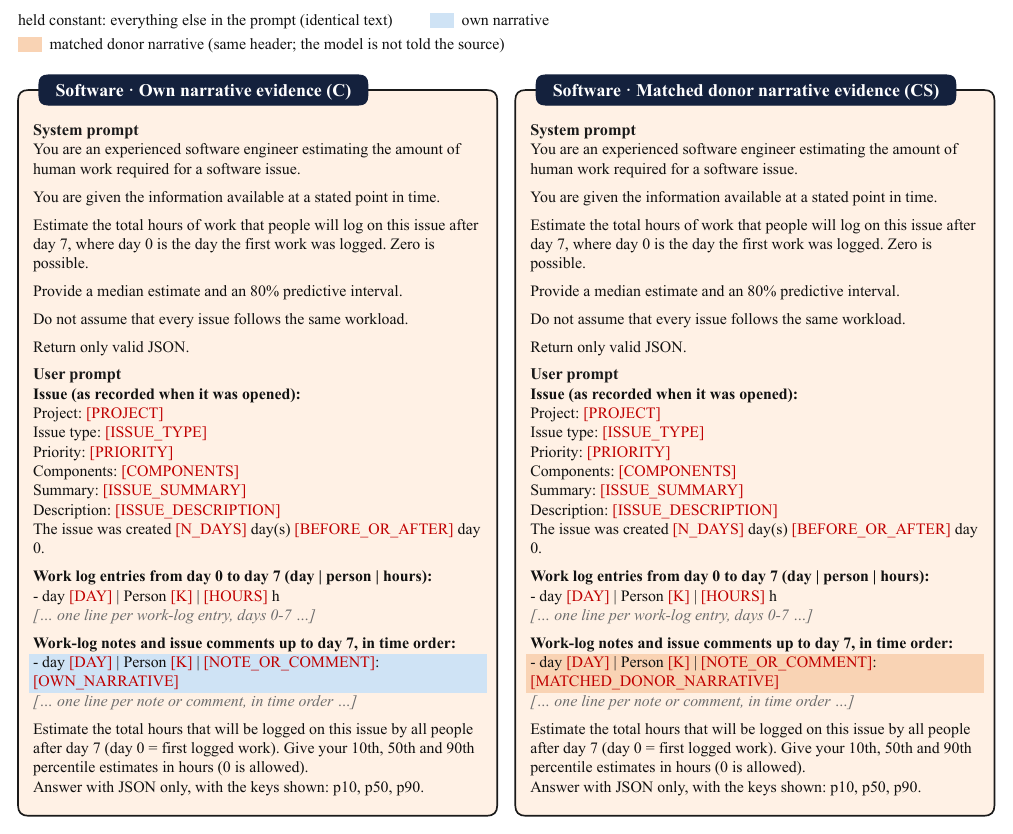}
    \caption{\textbf{Own-versus-donor narrative intervention
    in the Software benchmark.}
    Comparison of information states C and CS for Jira
    issues. The intervention substitutes matched-donor
    narrative evidence without revealing its source
    to the forecasting model.}
    \label{fig:prompt_C_vs_CS_software}
\end{figure*}

Figures~\ref{fig:prompt_C_vs_CS_legal} and
\ref{fig:prompt_C_vs_CS_software} illustrate the
own-versus-donor narrative interventions in the two
domains. These interventions replace the target task's
narrative with text from a matched donor while keeping
the remaining prompt information unchanged. The models
are not informed whether the narrative belongs to the
target task or a donor.

\clearpage

\end{document}